\documentclass[11pt,letterpaper,logo,onecolumn,nocopyright]{microsoft}
\usepackage{xurl}
\usepackage{tikz}
\usepackage{flafter}
\hypersetup{
  pdftitle={The Price of Local Stopping in Distributed Mean Estimation},
  pdfauthor={Shrey Shah and Pashmina Cameron}
}
\usetikzlibrary{arrows.meta,shapes.geometric}
\tikzset{
  diagram step/.style={
    draw=msmidgray, fill=msoffwhite, rounded corners=2pt,
    minimum height=29pt, inner xsep=4pt, inner ysep=3pt,
    text=msblueblack, font=\small, align=center
  },
  diagram exchange/.style={
    diagram step, draw=msdarkblue, fill=msband1, font=\small\bfseries
  },
  diagram label/.style={
    anchor=west, font=\small\bfseries, text=msblueblack, inner sep=0pt
  },
  diagram arrow/.style={
    -{Latex[length=4pt,width=3pt]}, draw=mswarmgray, line width=0.7pt
  }
}
\newtheorem{theorem}{Theorem}
\newtheorem{proposition}[theorem]{Proposition}
\newtheorem{lemma}[theorem]{Lemma}
\newtheorem{corollary}[theorem]{Corollary}
\newcommand{\E}{\mathbb E}
\newcommand{\Prb}{\mathbb P}
\newcommand{\ind}{\mathbf 1}
\newcommand{\Var}{\operatorname{Var}}

\newcounter{algorithm}
\newsavebox{\algbox}
\newenvironment{algobox}[2]{%
  \begin{figure}[htbp]\refstepcounter{algorithm}\label{#1}%
  \begin{lrbox}{\algbox}\begin{minipage}{0.94\linewidth}\small
  \textbf{Algorithm \thealgorithm. #2}\par\medskip
}{%
  \end{minipage}\end{lrbox}\centering
  \fbox{\usebox{\algbox}}\end{figure}
}

\title{The Price of Local Stopping in Distributed Mean Estimation}
\author{Shrey Shah and Pashmina Cameron}
\date{}
\begin{document}

\begin{abstract}
LLM evaluations use repeated trials to compare checkpoints, check regressions,
and measure reliability across tasks and slices. We study how feedback changes
the sample cost of simultaneous fixed-width intervals for bounded means.
Workers estimate fixed sets of means and, without feedback, stop using only
local observations. For every such procedure valid over all bounded laws, we prove
a pointwise sample lower bound determined by the entropy of the ownership
partition. The bound holds with shared randomness, adaptive sampling, and
unrestricted joint analysis of all records.
On unknown narrow supports, this yields a logarithmic dependence on the number
of equally sized workers. One exchange of pass/fail bits and their conjunction
removes the ownership cost and attains the fully coordinated sample complexity.
We characterize the dependence on marginal variance and on the fixed set of
workers eligible for feedback. For mixed workloads, a pilot selects means
for shared validation; confidence sequences estimate all remaining means.
In a repeated-response evaluation on addition prompts, this policy uses
$16.8\%$ fewer samples
than the strongest tested isolated control over four response replicates,
with higher cost in the replicate whose shared check fails.
\end{abstract}
\maketitle

\section{Introduction}
\label{sec:introduction}

LLM evaluations use repeated trials to compare checkpoints, check
regressions, and measure reliability across tasks and slices
\cite{llamateam2024llama3}. DeepSeek-R1 evaluates reasoning accuracy
during RL training using repeated responses to each question
\cite{deepseekai2025r1}; agent evaluations repeat tool-using episodes
\cite{yao2024taubench}. For reports with an interval for each
task or slice, we study simultaneous coverage: all intervals must contain
their respective means. Examples include per-task success probabilities and rates
of safety violations or false refusals across specified slices.

In a batch evaluation of a fixed checkpoint, worker jobs can score
responses for their assigned tasks and write the traces to a shared store.
If each job decides when to finish, the analyst can pool the traces but
cannot use them to change what those jobs sampled. A scheduler that can
reply before the jobs finish can request additional trials. We compare
these two interfaces while holding the checkpoint, task assignment,
scoring rule, and sampling law fixed. Each trial is an independent
response, prompt draw, or reset episode scored in $[0,1]$.

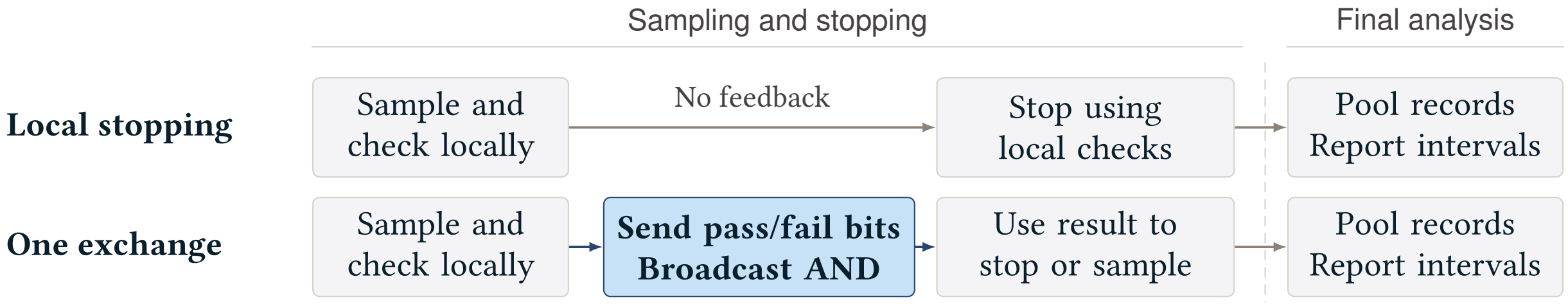
\begin{figure}[tbp]
\centering
\begin{tikzpicture}[x=1cm,y=1cm]
\node[font=\footnotesize\sffamily, text=msdarkgray] at (7.95,1.08)
  {Sampling and stopping};
\node[font=\footnotesize\sffamily, text=msdarkgray] at (14.62,1.08)
  {Final analysis};
\draw[msmidgray] (3.15,0.83) -- (12.74,0.83)
                (13.19,0.83) -- (16.05,0.83);
\draw[densely dashed,msmidgray] (12.97,0.67) -- (12.97,-1.80);
\node[diagram label] at (0,0) {Local stopping};
\node[diagram label] at (0,-1.23) {One exchange};
\node[diagram step, text width=2.35cm] (local-check) at (4.48,0)
  {Sample and\\check locally};
\node[diagram step, text width=2.78cm] (local-stop) at (11.12,0)
  {Stop using\\local checks};
\node[diagram step, text width=2.55cm] (local-pool) at (14.62,0)
  {Pool records\\Report intervals};
\node[diagram step, text width=2.35cm] (shared-check) at (4.48,-1.23)
  {Sample and\\check locally};
\node[diagram exchange, text width=2.92cm] (exchange) at (7.76,-1.23)
  {Send pass/fail bits\\Broadcast AND};
\node[diagram step, text width=2.78cm] (shared-stop) at (11.12,-1.23)
  {Use result to\\stop or sample};
\node[diagram step, text width=2.55cm] (shared-pool) at (14.62,-1.23)
  {Pool records\\Report intervals};
\draw[diagram arrow] (local-check) --
  node[above=2pt,font=\footnotesize,text=msdarkgray] {No feedback}
  (local-stop);
\draw[diagram arrow] (local-stop) -- (local-pool);
\draw[diagram arrow, draw=msdarkblue] (shared-check) -- (exchange);
\draw[diagram arrow, draw=msdarkblue] (exchange) -- (shared-stop);
\draw[diagram arrow] (shared-stop) -- (shared-pool);
\end{tikzpicture}
\caption{With either interface, the analyst receives every observation.
A single exchange during sampling lets the shared check determine
whether workers stop or take more observations.}
\label{fig:acquisition_interfaces}
\end{figure}

\label{sec:worked_example}
A shared validation decision can reduce the required number of trials.
Consider two workers that use initial data to propose intervals and
fresh data to check them. With separate stopping, each check controls
its contribution to the family error. A joint decision releases both
intervals when both checks pass. If either proposal is false, erroneous
release requires that false proposal to pass, so its check can use the
entire error allowance for the joint decision. This is intersection--union testing
\cite{berger_hsu1996}. A failed joint check triggers further sampling,
including at a worker whose own check passed. The decision therefore
requires feedback before acquisition ends
(Figure~\ref{fig:acquisition_interfaces};
Appendix~\ref{app:two_worker}).

Our lower bound covers every valid local acquisition rule, including
adaptive sampling, shared randomness, and unrestricted
joint analysis of complete stopped records. Divide $m$ coordinates
among $g$ workers, with $b_h$ at worker $h$. Let $\delta$ be the
family error and set
\[
 \lambda=\log(1/\delta),\qquad
 H=\sum_h\frac{b_h}{m}\log\frac{m}{b_h}.
\]
Our contributions are:
\begin{enumerate}
\item Every isolated procedure valid at all bounded laws uses
$\Omega(m(\lambda+H)/w)$ expected observations at every law for
target width $w$. On unknown marginal supports of diameter at most
$w/4$, matching policies attain this order in isolation and
$\Theta(m\lambda/w)$ with one exchange. Equal worker sizes give
$H=\log g$.
\item A variance-class analysis separates this validation cost from
learning noisy means, identifying when feedback reduces total work.
A pilot-screened policy gives finite savings on mixed workloads,
supported by a repeated-response LLM evaluation.
\item If a fixed set of workers cannot receive feedback, its entropy
remains in the optimal cost despite unrestricted uploads. With one
coordinate per worker and fixed confidence, the coordinated order
requires feedback to reach all but $O(m/\log m)$ workers.
\end{enumerate}
The support and variance conditions specify where work is measured;
coverage remains valid at every bounded law. We measure the total
number of observations under fixed ownership. Parallel simulation
and federated evaluation with fixed participants provide further applications.

\section{Problem formulation}
\label{sec:model}

\paragraph{Data and coverage.}
Workers $h=1,\ldots,g$ own nonempty sets $G_h$ that partition $m$
coordinates, with $b_h=|G_h|$. Ownership is fixed. Replicate vectors
$X_t\in[0,1]^m$ are IID, with $\theta_j=\E X_{j,t}$ and possible
within-vector dependence. A unit-cost query reveals one previously
unqueried pair $(j,t)$ owned by that worker. Choosing or skipping an
index reveals no value. Total work is $S=\sum_jT_j$, where $T_j$
counts queries at coordinate $j$.

Let $\mathcal V$ be all bounded joint-vector laws and $\mathcal B$ its
independent-coordinate subclass. We give results for either
$\mathcal C\in\{\mathcal B,\mathcal V\}$. A valid policy returns
$I_j\subseteq[0,1]$ after finitely many queries almost surely at
every $P\in\mathcal C$, with diameter at most $w$ and
\[
 \Prb_P\{\theta_j\in I_j\text{ for every }j\}\ge1-\delta
 \qquad(P\in\mathcal C).
\]
The widths may depend on the data. Throughout, $0<w\le1/16$,
$0<\delta\le1/20$, logarithms are natural, and constants in
$\lesssim$ and $\asymp$ are universal.

\paragraph{Acquisition interfaces.}
Under isolation, each worker chooses its queries and stopping
time from its own observations and a data-independent seed, which may
be shared. Local allocation, row choices, and the number of sampling
phases are unrestricted. The acquisition maps and seed law are fixed as
the data-generating law varies.

After all workers stop, the analyst receives every queried pair and
value, local order, stopping decision, and the seed, and may analyze
them jointly without restriction. Records may also be collected
passively during sampling, provided collection sends no information
that changes a worker's acquisition.

A one-barrier policy has two local phases separated by an
exchange: each worker sends one bit and receives the conjunction of
all bits. This uses $g$ upstream bits and one bit of common downstream
content, delivered to every worker. Under full coordination,
every acquisition decision may use all observations collected so far.
Ownership and scalar query prices are the same in all three interfaces.

Any data-dependent signal that changes another worker's acquisition
counts as feedback, including timing or cancellation. Our constructions
use fixed caps and public phase boundaries, without extra readiness
signals. Appendix~\ref{app:formal_model} gives the formal policy maps
and timing conventions.

\paragraph{Work classes and benchmarks.}
The class $\mathcal A_w(\mathcal C)$ consists of laws whose marginal
essential supports have diameter at most $w/4$, with unknown support
intervals. We require
\[
 \text{validity on }\mathcal C
 \qquad\text{and measure work on }
 \mathcal A_w(\mathcal C)\subset\mathcal C.
\]
Thus a procedure must also cover laws with rare observations outside
an apparently narrow support. If the support condition were supplied
as a guarantee, one observation per coordinate would suffice.

Write $\Pi_a(\mathcal C)$ for valid policies with interface $a$, and define
\[
 \mathfrak C_a(P;\mathcal C)
 =\inf_{\pi\in\Pi_a(\mathcal C)}\E_P S_\pi,\qquad
 \mathfrak M_a(\mathcal D;\mathcal C)
 =\inf_{\pi\in\Pi_a(\mathcal C)}
      \sup_{P\in\mathcal D}\E_P S_\pi.
\]
The pointwise infimum may choose a different policy valid on
$\mathcal C$ at each $P$, without supplying $P$ to that policy.
The minimax benchmark chooses one policy for the class. Our lower bound holds for every
valid policy at every law; each upper bound uses one policy
throughout its work class.

\section{The cost of local stopping}
\label{sec:record_converse}

The lower bound holds for arbitrary local acquisition maps and
terminal estimators. It applies directly to the complete stopped
records produced by these maps.

\begin{theorem}[The cost of isolated stopping]
\label{thm:isolated_pointwise}
For $\mathcal C=\mathcal B$ or $\mathcal V$, every isolated policy
valid on all $\mathcal C$ satisfies
\[
 \E_P S\ge\frac{3m}{160w}(\lambda+H)
 \qquad\text{for every }P\in\mathcal C.
\]
\end{theorem}

\paragraph{Proof outline.}
Fix a baseline law $P$. Independently at each worker, choose one
coordinate uniformly and a fair hidden bit. A zero bit leaves the
coordinate unchanged. A one bit independently replaces each replicate, with
probability $4w$, by the endpoint farthest from its baseline mean.
The mean moves by at least $2w$, so a covering width-$w$ interval
distinguishes the two cases. Every fixed alternative is an IID law
in the validity class; apply coverage to each before averaging.

Give a hypothetical decoder the complete baseline array and the
shared seed. Conditional on them, each worker's baseline record is
fixed. If no replacement hits a queried cell, induction reproduces
the entire local history: the same values lead to the same adaptive
queries and stopping decision. For $S_h=\sum_{j\in G_h}T_j$, the changed
experiment therefore puts mass at least
\[
 \alpha_h=\frac1{b_h}\sum_{j\in G_h}(1-4w)^{T_j}
 \ge e^{-8wS_h/b_h}
\]
on the unchanged record. The best fair-bit decoder still errs with
probability at least $\alpha_h/2$.

Isolation makes the remaining hidden inputs independent across
workers, even when baseline coordinates are dependent. Conditional
on the array and seed, the best probability of decoding all bits from
all records is at most $\prod_h(1-\alpha_h/2)$. Simultaneous coverage
requires its average to be at least $1-\delta$. Hence
$K=\sum_h\alpha_h\le10\delta$ on a baseline event of probability
at least $3/4$.

With $\rho_h=b_h/m$ and $q_h=\alpha_h/K$, the work on this event satisfies
\[
 \frac{8wS}{m}
 \ge\sum_h\rho_h\log(1/\alpha_h)
 =H+\log(1/K)+D(\rho\|q)
 \ge (H+\lambda)/5,
\]
using nonnegativity of relative entropy and $\lambda\ge\log20$.
Averaging proves the bound. Appendix~\ref{app:record_converse}
gives the complete proof, including the treatment of almost-sure termination.

The decoder's information includes all stopped records and the
baseline array, so the bound includes unrestricted terminal pooling.
With feedback, one worker's queries can depend on another's hidden
change, breaking the conditional factorization across workers.

\section{Optimal costs with one exchange}
\label{sec:matching_policies}

An anchor observation $c_j$ proposes
$I_j=[c_j-w/2,c_j+w/2]\cap[0,1]$. A fresh observation passes a check
if it lies within $w/4$ of $c_j$. When the interval misses its mean,
\[
 w/2<|\theta_j-c_j|
 \le\E|X_j-c_j|
 \le w/4+\Prb\{|X_j-c_j|>w/4\}.
\]
A check therefore detects a false proposal with probability at least
$w/4$. Set
\[
 \kappa=-\log(1-w/4),\qquad
 n(\gamma)=\left\lceil\frac{\log(1/\gamma)}{\kappa}\right\rceil.
\]
A false proposal passes all $n(\gamma)$ checks with probability at
most $\gamma$.

A release group keeps or discards its proposed intervals
together. If the group contains a false proposal, releasing it
requires that proposal to pass. One allowance therefore controls
the group even with dependent coordinates. Isolated workers form
separate groups; the barrier combines them into one.

\begin{algobox}{alg:basic}{Candidate validation with fixed-sample fallback}
\begin{enumerate}
\item At coordinate $j$, take anchor $c_j=X_{j,1}$ and propose
$[c_j-w/2,c_j+w/2]\cap[0,1]$.
\item Take all $n(\gamma)$ prescribed checks at indices
$2,\ldots,n(\gamma)+1$ of each coordinate in a release group.
A coordinate passes if every check is within $w/4$ of its anchor.
\item Release a group's candidates if all its coordinates pass.
Otherwise take the next
$N=\lceil(2/w^2)\log(4m/\delta)\rceil$ observations at each coordinate
in that group and report clipped radius-$w/2$ intervals around the
new empirical means.
\end{enumerate}
Under isolation, worker $h$ is one release group and uses
$\gamma_h=\delta b_h/(2m)$. With one barrier, all coordinates
form one release group and use $\gamma=\delta/2$.
\end{algobox}

Candidate allowances total $\delta/2$ in either interface. For the
remaining $\delta/2$, reserve each fallback block in advance and define
its interval whether or not it is acquired. Hoeffding bounds each
such latent interval's miss probability by $\delta/(2m)$.
Every actual fallback miss lies in one of these events, so a union
bound proves coverage without conditioning on branch selection.
Every branch has a finite deterministic cap.

On $\mathcal A_w$, all observations lie within $w/4$ of the anchor:
every proposal covers and every check passes. The exact counts are
\[
 \sum_h b_h[1+n(\delta b_h/(2m))]
 \quad\text{in isolation},\qquad
 m[1+n(\delta/2)]\quad\text{with the barrier}.
\]
These counts match the converse in order.

\begin{corollary}[Optimal costs on unknown narrow supports]
\label{cor:barrier}
For $\mathcal C=\mathcal B$ or $\mathcal V$, at every
$P\in\mathcal A_w(\mathcal C)$,
\[
 \mathfrak C_{\rm iso}(P;\mathcal C)\asymp
 \frac{m(\lambda+H)}w,\qquad
 \mathfrak C_{\rm bar}(P;\mathcal C)\asymp
 \mathfrak C_{\rm full}(P;\mathcal C)\asymp\frac{m\lambda}w.
\]
These are also the minimax orders on $\mathcal A_w(\mathcal C)$,
attained by one finite-cap policy per interface throughout the class.
\end{corollary}

The fully coordinated lower bound follows by serializing all queries
under one controller. Theorem~\ref{thm:isolated_pointwise} then applies
with one acquisition group and $H=0$, preserving information and cost.
The isolated count uses $\sum_h b_h\log(m/b_h)=mH$.
A larger worker receives a larger error allowance because it pays
for each extra check at all its coordinates.

For an explicit finite instance, take $m=256$, $w=1/16$, and
$\delta=1/32$. A fixed barrier policy uses $17{,}152$ observations
on deterministic endpoint laws, while every valid isolated policy
needs more than $32{,}768$ in expectation
(Theorem~\ref{thm:finite_separation}). These costs count scalar
observations. Appendix~\ref{app:continuation} incorporates an additive
exchange cost.

\section{Partial feedback}
\label{sec:partial_feedback}

Suppose a fixed set $U$ of workers can upload observations but cannot
receive information that changes their acquisition. Each uses only
local data and the data-independent seed to query and stop. All other
workers may use these uploads and interact without restriction,
subject to fixed ownership. Terminal pooling remains unrestricted.
Write $\Pi_U(\mathcal C)$ for valid policies in this interface, and let
\[
 n=\sum_{h\in U}b_h,\qquad
 H_U=\sum_{h\in U}\frac{b_h}{n}\log\frac{n}{b_h}\quad(n>0),
\]
with $nH_U=0$ when $U$ is empty. Use subscript $U$ for their costs.

\begin{theorem}[Optimal costs under partial feedback]
\label{thm:directed_feedback}
For either $\mathcal C=\mathcal B$ or $\mathcal V$, every
$\pi\in\Pi_U(\mathcal C)$ satisfies
\[
 \E_P S_\pi\ge\frac{3}{320w}\bigl(m\lambda+nH_U\bigr)
 \qquad(P\in\mathcal C).
\]
At every $P\in\mathcal A_w(\mathcal C)$,
\[
 \mathfrak C_U(P;\mathcal C)
 \asymp\frac{m\lambda+nH_U}{w}.
\]
One fixed finite-cap policy attains the upper bound throughout
$\mathcal A_w(\mathcal C)$, so it is also the minimax order there.
\end{theorem}

The workers in $U$ still generate separate stopped records. Interaction
among the remaining workers leaves these acquisition records unchanged,
so their entropy contribution persists. For the matching upper bound, retain
each worker in $U$ as a separate release group and combine all others
into one. Appendix~\ref{app:directed_feedback} proves both bounds.

\paragraph{Feedback reach under singleton ownership.}
For singleton ownership, $r=|U|$ gives cost
$\asymp(m\lambda+r\log r)/w$, with $r\log r=0$ at $r=0$.
At fixed $\delta$, this has the coordinated order exactly when
$r=O(m/\log m)$. Leaving a fixed positive fraction without feedback
retains the logarithmic cost.

The recipient set is fixed before sampling; adaptive recipient
selection remains an open problem.

\section{Learning and validation costs}
\label{sec:scope_of_gain}

The narrow-support result identifies the cost of validating a mean
against rare outcomes absent from the observed record. At higher
variance, estimating the mean can dominate this validation cost.
The following analysis separates these contributions.

Let $A=\log(m/\delta)$ and
\[
 \mathcal F_\nu(\mathcal C)
 =\{P\in\mathcal C:\Var_P(X_{j,1})\le\nu
       \text{ for every }j\},\qquad w^2\le\nu\le1/4.
\]
Expected work is measured on this class, and validity is required
on all $\mathcal C$. The upper policies take $\nu$ as a tuning input;
coverage and finite return hold for every value of that input.

\begin{theorem}[Learning and validation across noise levels]
\label{thm:variance_class}
For $\mathcal C=\mathcal B$ or $\mathcal V$,
\[
\begin{aligned}
 \mathfrak M_{\rm iso}(\mathcal F_\nu(\mathcal C);\mathcal C)
 &\asymp m\left(\frac{\lambda+H}{w}+\frac{\nu A}{w^2}\right),\\
 \mathfrak M_{\rm bar}(\mathcal F_\nu(\mathcal C);\mathcal C)
 &\asymp\mathfrak M_{\rm full}(\mathcal F_\nu(\mathcal C);\mathcal C)
 \asymp m\left(\frac{\lambda}{w}+\frac{\nu A}{w^2}\right).
\end{aligned}
\]
For each fixed $\nu$, one finite-cap policy per interface
attains its upper bound throughout the class.
\end{theorem}

The shared decision removes the ownership term $mH/w$. The learning
term $m\nu A/w^2$ is a minimax cost over the variance class; the
validation term is a lower bound at every law. The proof combines
a Bernoulli-sign learning lower bound with this pointwise validation
bound. For the upper bound, a pilot proposes intervals, fresh checks
validate them, and a reserved fallback ensures coverage over all bounded laws
(Appendix~\ref{app:variance_class}).

The ratio of the minimax costs is of order
$1+H/(\lambda+\nu A/w)$. When $\nu\ge w$, the learning term bounds this ratio
by a universal constant. When $\nu A\le w\lambda$, coordinated validation
dominates learning: the pointwise costs throughout
$\mathcal F_\nu$ are $m(\lambda+H)/w$ in isolation and $m\lambda/w$
with feedback (Corollary~\ref{cor:low_variance_pointwise}).

For task- or slice-specific failure indicators, rare failures give
small variance despite support $\{0,1\}$. High-reliability evaluation
therefore provides a setting for these savings when failure rates
are uniformly small across the reported coordinates. Mixed workloads,
with both stable and noisy coordinates, motivate the policy below.

\section{Mixed workloads and LLM evaluation}
\label{sec:experiment}

The anchor construction releases its candidates only if every check
passes, so a noisy coordinate can prevent release. We use a fixed
pilot of $k$ observations per coordinate to select a subset for shared
validation. Coordinates outside this subset complete confidence
sequences (CSs), preserving the simultaneous report for all means.
This policy uses no variance input. We establish finite work bounds
for mixed laws and evaluate its sample cost on repeated LLM responses.

An all-zero or all-one pilot proposes an endpoint interval. Fresh
observations check each proposal while a CS reuses every observation.
Workers exchange their all-pass bits. If the conjunction passes,
they release the eligible proposals; otherwise they continue the
same streams to stricter local checks, using CS intervals wherever
a candidate is not released. Every pilot and subsequent observation
is charged. Algorithm~\ref{alg:pilot_overview} and its exact thresholds
are in Appendix~\ref{app:pilot_release}.

The policy is valid over all bounded laws and uses no more samples on any
array than matched isolation, which starts directly with the
stricter local checks (Proposition~\ref{prop:pilot_release}). We also
compare with an unfiltered isolated control, which uses one
endpoint anchor instead of the pilot and spends the full family
allowance. The finite result below establishes savings over both
specified controls on a mixed law whose deterministic coordinates
are unknown to the policies.

\par\noindent\begin{minipage}{\linewidth}
\begin{proposition}[Specified controls on a mixed law]
\label{prop:finite_mixed_controls}
Let $m=g=128$, $w=1/16$, $\delta=.05$, and $k=16$, with checks after
every observation. On any law with
126 deterministic endpoint coordinates and two Bernoulli$(1/2)$
coordinates, the implemented policy satisfies
\[
 \E(S_{\rm unfiltered}-S_{\rm shared})>7{,}300,
 \qquad
 \E(S_{\rm matched}-S_{\rm shared})>10{,}709.
\]
All coordinates are estimated, and neither policy is given their laws.
\end{proposition}
\end{minipage}\par

The proof includes the CS completion cost of the noisy coordinates and bounds
the probability that the pilot admits one into the shared check.
Their CS expectations cancel when comparing the two procedures
(Appendix~\ref{app:mixed_work}). A further bound covers heterogeneous
nonzero Bernoulli error rates (Proposition~\ref{prop:bernoulli_release}).

We evaluate a fixed Qwen2.5-1.5B-Instruct checkpoint
\cite{qwen2024qwen25} on 128 randomly selected two-digit addition
prompts, one per worker. We target width $1/16$ and simultaneous
coverage $.95$, with $k=16$. We use two development batches to set
the policy and evaluate it on four response replicates of the same tasks.
The experiment measures sample cost for unknown response probabilities.

\begin{figure}[tbp]
\centering
\begin{tikzpicture}[
  x=0.96cm, y=0.61cm, font=\footnotesize, text=msblueblack,
  passed/.style={fill=msdarkblue},
  screened/.style={fill=msfill7},
  failed/.style={fill=msdata3!70!black},
  left label/.style={anchor=west, inner sep=0pt},
  right label/.style={anchor=east, inner sep=0pt}
]
\fill[msoffwhite] (-13.48,2.57) rectangle (3.58,3.43);
\foreach \tick in {-10,-8,-6,-4,-2,0,2} {
  \draw[msmidgray,line width=0.3pt] (\tick,0.47) -- (\tick,4.44);
  \node[anchor=north,text=msdarkgray] at (\tick,0.41) {$\tick$};
}
\draw[mswarmgray,line width=0.55pt] (-10,0.47) -- (2,0.47);
\node[left label,font=\footnotesize\bfseries] at (-13.37,4.78) {Replicate};
\node[left label,font=\footnotesize\bfseries] at (-11.62,4.78) {Shared check};
\node[right label,font=\footnotesize\bfseries] at (3.46,4.78) {Net change};
\foreach \rep/\outcome/\passdelta/\screendelta/\faildelta/\net in {
  1/Pass/-9.702/0.512/0/{-9{,}190},
  2/{\textbf{Fail}}/1.008/0.348/0.187/{+1{,}543},
  3/Pass/-9.702/0.462/0/{-9{,}240},
  4/Pass/-9.702/0.420/0/{-9{,}282}
} {
  \pgfmathtruncatemacro{\row}{5-\rep}
  \pgfmathsetmacro{\screenstart}{max(0,\passdelta)}
  \pgfmathsetmacro{\screenend}{\screenstart+\screendelta}
  \fill[passed] (0,{\row-0.22}) rectangle (\passdelta,{\row+0.22});
  \fill[screened] (\screenstart,{\row-0.22}) rectangle (\screenend,{\row+0.22});
  \fill[failed] (\screenend,{\row-0.22}) rectangle
    ({\screenend+\faildelta},{\row+0.22});
  \node[left label] at (-11.62,\row) {\outcome};
  \node[left label] at (-13.37,\row) {\rep};
  \node[right label,font=\footnotesize\bfseries\boldmath] at (3.46,\row) {$\net$};
}
\draw[msdarkgray,line width=0.5pt] (0,0.47) -- (0,4.44);
\foreach \position/\style/\name in {
  -12.85/passed/{Passed initial check},
  -7.52/screened/{Screened out by pilot},
  -2.02/failed/{Failed initial check}
} {
  \fill[\style] (\position,5.48) rectangle ({\position+0.36},5.71);
  \node[left label] at ({\position+0.49},5.595) {\name};
}
\node[font=\small] at (-4,-0.57)
  {One exchange minus full-budget CSs (thousands of responses)};
\end{tikzpicture}
\caption{Paired changes in scored responses with one exchange relative to
full-budget confidence sequences on the same 128 addition prompts.
Each segment sums the changes for prompts with the indicated pilot or
initial check outcome. The shared check passes only if every eligible
prompt passes. In replicate 2, the 126 prompts that passed their initial
check accounted for $1{,}008$ of the $1{,}543$ extra responses.
Table~\ref{tab:prospective} gives the policy totals.}
\label{fig:response_counts}
\end{figure}
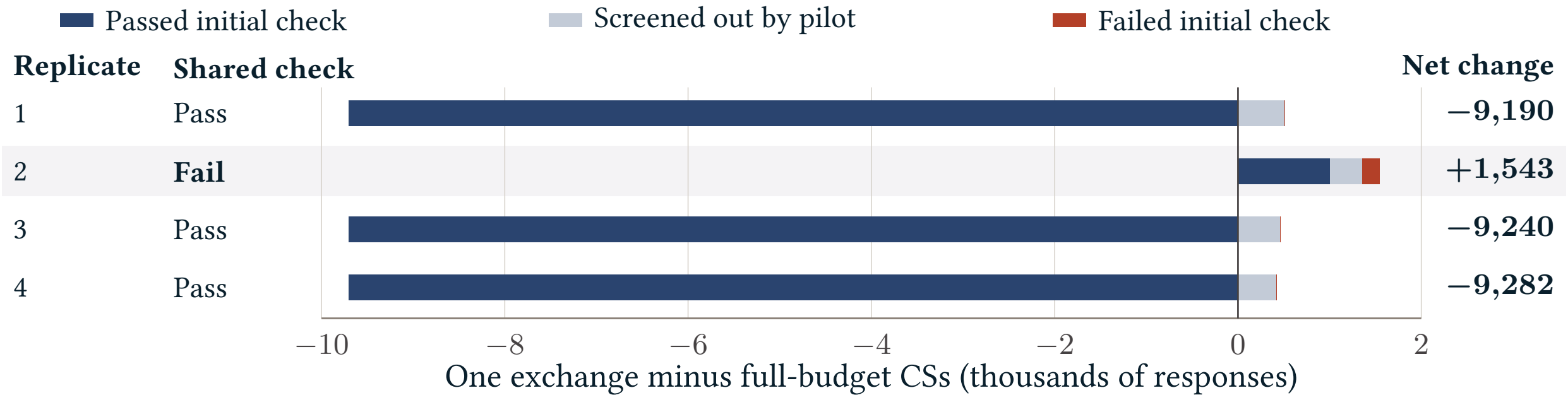

Across the four replicates, the shared policy uses $22.2\%$ fewer
responses than full-budget CSs and $16.8\%$ fewer than the strongest
tested isolated control (Table~\ref{tab:prospective}). It uses
$23.5\%$ fewer completion tokens than full-budget CSs.

\Needspace{4\baselineskip}
In replicate 2, one eligible prompt reaches the check cap without
passing, so the shared policy uses the same prefixes as matched
isolation. The shared policy uses $5.2\%$ more responses than
full-budget CSs in this replicate (Figure~\ref{fig:response_counts}).

On GSM8K~\cite{cobbe2021gsm8k}, the shared check fails in both
batches and costs exceed those of full-budget CSs.
Appendix~\ref{app:pilot_release} gives the evaluation
methods and sensitivity analyses for pilot size, checking frequency, and ownership.

\section{Related work}
\label{sec:related}

\paragraph{Sequential estimation and joint error control.}
Fixed-width sequential estimation includes one mean
\cite{chow1965fixedwidth} and simultaneous means
\cite{raatikainen1993simultaneous}.
Empirical Bernstein stopping, confidence sequences, and
betting methods adapt sampling to observations
\cite{mnih2008bernstein,howard2021confidence,
waudby_smith2024betting}.
Our policy class includes local acquisition rules based on these
methods. The converse applies to their complete records regardless
of the estimator used.

The matching construction applies intersection--union testing
\cite{berger_hsu1996} with weighted error allowances
\cite{roeder_wasserman2009weighted}.
Our converse establishes the corresponding unavoidable cost for
arbitrary valid acquisition rules and terminal analysts.
Sequential multiple testing can update decisions using
other streams \cite{bartroff_song2014}; those updates are
feedback here when they change another worker's acquisition.
Combining e-values after workers stop is allowed terminal
analysis \cite{ramdas2023safe,vovk_wang2021evalues} and is
therefore covered by the converse.

\paragraph{Parallel simulation.}
Parallel ranking-and-selection studies how sequential screening,
workload allocation, and parallel execution interact.
Luo et al.~\cite{luo2015parallel} develop fully sequential
parallel selection procedures, while
Ni et al.~\cite{ni2013parallel} examine random completion
times, statistical validity, and master-worker screening;
Hong et al.~\cite{hong2021review} survey fixed-precision
and fixed-budget selection.
Their target is selecting a best simulated system.
Here the target is simultaneous fixed-width intervals
for every owned mean, with coverage over all bounded laws.
We fix coordinate ownership and compare which acquisition
decisions may use feedback while allowing unrestricted
terminal pooling.

\paragraph{Communication and adaptation.}
Communication-constrained estimation limits information
reaching the analyst \cite{zhang2013distributed,
braverman2016distributed}; interactive inference lets
channels depend on earlier messages
\cite{acharya2022interactive}.
Decentralized detection studies local sensors and fusion
centers \cite{tsitsiklis1988decentralized,
veeravalli1993decentralized}.
Our converse gives the analyst every observation, the seed,
and all stopping records. It establishes a sample cost even
when uploads have no information or bit limit.
The directed-feedback theorem retains this cost at workers
denied incoming information while everyone else may interact.

Collaborative best-arm identification selects an arm and
can let each player sample any arm
\cite{hillel2013distributed,tao2019collaborative}.
Batched bandits restrict adaptation while controlling regret
\cite{perchet2016batched}.
Our target is an interval for every mean under fixed ownership,
and terminal communication is unrestricted.

The broad-validity requirement is related to honest
adaptation \cite{low1997confidence,cai_low2004adaptation}:
requiring coverage beyond a favorable class can impose
cost within it. We identify how this cost depends on the
acquisition interface.

\section{Discussion}

Under fixed ownership, the entropy of the ownership partition
determines the cost of local stopping on unknown narrow supports.
One shared decision during acquisition removes this cost, whereas
unrestricted uploads preserve it at workers without incoming feedback.

For LLM evaluation, the result concerns repeated trials of a fixed
checkpoint or configuration, including reliability estimates and
checkpoint comparisons. The variance analysis identifies when validation is a substantial
part of the work. Pilot screening permits shared release on mixed
workloads. Its savings depend on which coordinates enter the shared check.
The empirical comparison measures sample cost on a fixed task set;
wall-clock savings and generalization across task populations require
separate measurement. System costs also depend on synchronization,
stragglers, physical fan-out, worker speeds, and heterogeneous trial costs.

Open problems include adapting the variance-class work guarantee to
an unknown cap, selecting feedback recipients adaptively, and
characterizing more general communication budgets. Extensions to
adaptively selected checkpoints, estimates used within RL updates,
and federated evaluation with random participation require models
that account for their additional dependence and acquisition constraints.

\label{maintext:end}

\section*{Acknowledgements}
We use GPT 5.4 for coding assistance, including both the experiments and the
LaTeX code for Figures~\ref{fig:acquisition_interfaces} and~\ref{fig:response_counts},
and for light editing of the manuscript.

\appendix
\section{Formal policy model}
\label{app:formal_model}

The query interface reveals a previously unqueried coordinate pair
$(j,t)$ of the infinite IID replicate array. Pair selection is a
measurable function of the history permitted by the interface.
Indices may be skipped without revealing their values. In particular,
an isolated worker cannot use outcomes queried by another worker, even
when they refer to the same replicate.

Collect private, shared and reporter randomness in a seed $Z$,
independent of the observation array and valued in a standard
Borel space. Conditional on $Z$, all policy maps are measurable
functions of the permitted histories. The reporter may receive
$Z$. These maps and the seed law stay fixed as the observation
law varies. Shared randomness coordinates the policy maps while
remaining independent of the observation array.

If $R_{h,k}$ is worker $h$'s ordered record
of its first $k$ queried pairs and values, its next action is
\[
 A_{h,k+1}=\phi_{h,k}(Z,R_{h,k})
 \in\{\mathrm{stop}\}\cup(G_h\times\mathbb N).
\]
The maps and seed law are fixed as the data-generating law varies;
each query must name an unqueried local cell.

An isolated worker's next query and its almost-surely finite stopping
rule use only its own queried outcomes and the seed. Local
adaptivity is unrestricted, including adaptive allocation among
coordinates, non-prefix index choices, and advance acquisition of
fallback observations. Its complete record includes queried pairs,
values, order and stopping decisions. Global ordering metadata is
measurable from these records and the seed. The terminal reporter may
use all records and the seed, discard local candidates, and
reanalyze the data jointly, but it cannot acquire new observations.

The one-barrier interface permits two local phases and one
conjunction broadcast as specified in Section~\ref{sec:model}.
All first phases finish before that broadcast; first-phase messages
are single bits. Later queries may use the received conjunction.
No arrival, readiness, completion or other data-dependent timing
signal is an additional input. Our finite-cap constructions implement
public phase boundaries by silent waiting. Sample counts are
preserved; elapsed time depends on this synchronization schedule.

Every admissible policy returns every required interval after
finitely many queries almost surely under each validity law.
Empty outputs, abstentions and intervals wider than $w$ do not
satisfy the coverage and width requirements. Metadata measurable from
the records and seed may reach the reporter, including while acquisition continues.
A passive scheduler may also observe completion. These observations
do not enlarge a worker's permitted history: any command or status
signal that changes its query or stopping map must obey the
acquisition interface. No bound on expected work under alternatives
is part of admissibility. The lower bounds treat cases of infinite
expected work under the baseline or a finite prior separately before
invoking integrability.

\section{Proof of the local-stopping lower bound}
\label{app:record_converse}

\begin{lemma}[Decoding independent record experiments]
\label{lem:record_ambiguity_main}
Let $B_1,\ldots,B_g$ be independent fair bits, independent of side
information $V$. Conditional on $V$, the pairs $(B_h,R_h)$ are
independent across $h$. Write $\mu_h$ and $\nu_h$ for the conditional
laws of record $R_h$ under $B_h=0$ and $B_h=1$. If they share a
subprobability measure of mass $\alpha_h$, then any decoder given
$V$ and all records recovers every bit with conditional probability
at most $\prod_h(1-\alpha_h/2)$.
\end{lemma}
\begin{proof}
Under a fair binary prior, optimal error is half the overlap of the two
record laws, hence at least $\alpha_h/2$ at worker $h$. Conditional on
$V$, the posterior factors over workers and the records are independent.
Thus the maximum posterior mass factors, and taking its expectation
gives the product of the individual optimal success probabilities.
\end{proof}

\begin{proof}[Lower bound in Theorem~\ref{thm:isolated_pointwise}]
Fix a baseline $P\in\mathcal C$ and an isolated policy valid on
$\mathcal C$, where $\mathcal C$ is $\mathcal B$ or $\mathcal V$.
Assume $\E_P S<\infty$, since otherwise the claim is immediate.

\paragraph{1. Alternative family.}
Generate the full infinite baseline array $U\sim P^{\otimes\mathbb N}$
and the independent policy seed $Z$. For each coordinate choose an
endpoint $e_j\in\{0,1\}$ with $|e_j-\theta_j|\ge1/2$.
Independently in each worker draw a fair bit $B_h$.
A zero bit leaves the worker unchanged. A one bit selects a uniformly
random coordinate in that worker and, at each replicate index, replaces its
baseline coordinate by $e_j$ with probability $4w$.
All masks, chosen coordinates and bits are independent of $(Z,U)$ and
independent between workers.

For each fixed choice of bits and coordinates, the changed vectors are
IID, with changed means at distance at least $2w$ from baseline.
If $P$ has independent coordinates, they remain independent.
Each fixed alternative therefore belongs to the same validity
class $\mathcal C$ as $P$. Coverage is applied separately to these
finitely many laws before averaging; their prior mixture need not
itself be IID.

\paragraph{2. Stopped-record overlap.}
Give $(Z,U)$ only to a hypothetical decoder. Conditional on these
variables, worker $h$'s baseline record is deterministic.
Let $Q_j(Z,U)$ be the finite set of replicate indices queried at
coordinate $j$ in this baseline record, with $|Q_j|=T_j$.
If coordinate $j$ is selected, no replacement on $Q_j(Z,U)$
reproduces the complete record. Induction over local queries
gives the same observed history, next queried pair and stopping
decision. Although the policy may choose indices adaptively,
these baseline sets are fixed conditional on $(Z,U)$.
The independent masks therefore give this event probability
$(1-4w)^{T_j(Z,U)}$.
The two conditional record laws thus share mass at least
\[
 \alpha_h(Z,U)=\frac1{b_h}\sum_{j\in G_h}(1-4w)^{T_j(Z,U)}
 \ge \exp\!\left(-\frac{8wS_h(Z,U)}{b_h}\right),
 \qquad S_h=\sum_{j\in G_h}T_j.
\]
The inequality uses $-\log(1-4w)\le8w$ and Jensen.

These conditional experiments are independent over workers: with the
baseline array and seed fixed, a worker's remaining inputs are only
its own bit, coordinate choice and masks. Isolation gives this conditional
independence; the worker records need not be independent given $Z$ alone.

Almost-sure return under the finite alternative family supplies,
by Fubini, a common full-measure set of $(Z,U)$ on which all
conditional policies return almost surely over the masks.
The following argument is restricted to this set and the baseline
finite-work set; almost-sure return suffices under the alternatives.

\paragraph{3. Joint decoding bound.}
Give the decoder the baseline means too. Declare bit zero in worker
$h$ precisely when all its reported intervals contain those means.
On the simultaneous-coverage event every declaration is correct:
under bit one, an interval of length at most $w$ cannot contain both a changed
mean and its baseline mean, which are at least $2w$ apart.
The decoder can use every record, so arbitrary terminal reanalysis
is included.

Put $K=\sum_h\alpha_h$. Lemma~\ref{lem:record_ambiguity_main} and
coverage averaged over the finite prior imply
\[
 1-\delta\le\E_{Z,U}\Prb(\widehat B=B\mid Z,U)
 \le\E_{Z,U}\prod_h(1-\alpha_h/2)
 \le\E_{Z,U}e^{-K/2}.
\]
The law of $(Z,U)$ is the same for every hidden bit vector.
Markov's inequality gives probability at least $3/4$ that
\[
 K\le-2\log(1-4\delta)\le10\delta.
\]

\paragraph{4. Ownership entropy.}
Set $\rho_h=b_h/m$. On this event, normalize the positive overlaps by
$\widetilde\alpha_h=\alpha_h/K$. Nonnegativity of relative entropy gives
\[
 \begin{split}
 \frac{8wS}{m}
 &\ge\sum_h\rho_h\log(1/\alpha_h)\\
 &=H-\log K+D(\rho\Vert\widetilde\alpha)\\
 &\ge H+\lambda-\log10
 \ge (H+\lambda)/5 .
 \end{split}
\]
The last inequality uses $\lambda\ge\log20$.
Here $S=S(Z,U)$ is exactly baseline work. Averaging over the event
of probability at least $3/4$ proves
$\E_P S\ge3m(\lambda+H)/(160w)$.
\end{proof}

\section{Validity and work of the basic construction}
\label{app:basic_upper}

\begin{proposition}[Validity and exact favorable-class counts]
\label{prop:basic_upper}
Algorithm~\ref{alg:basic} is valid on all $\mathcal V$.
Throughout $\mathcal A_w(\mathcal V)$ its counts are almost surely
\begin{equation}
 S_{\rm iso}=m+\sum_h b_h\,n\!\left(\frac{\delta b_h}{2m}\right),
 \qquad
 S_{\rm bar}=m+m\,n(\delta/2).
 \label{eq:exact_basic_counts}
\end{equation}
The corresponding orders are $m(\lambda+H)/w$ and $m\lambda/w$.
\end{proposition}

\begin{proof}
Condition on the anchor vector. The detection bound in
Section~\ref{sec:matching_policies} gives a probability at most
$(1-w/4)^{n(\gamma)}\le\gamma$ that a false candidate passes.
Select one false candidate, if any, in each release group using
only the anchors and fixed means. A false group release requires this
candidate to pass. In isolation the group allowances sum to
$\sum_h\delta b_h/(2m)=\delta/2$. With one exchange there is one
group with allowance $\delta/2$.

For each coordinate, define the fallback interval on its reserved
block, even if that block is never acquired. Hoeffding bounds each
latent miss by $2e^{-Nw^2/2}\le\delta/(2m)$. The union of these events
contains every actual fallback miss and contributes at most $\delta/2$.
The two allowances establish coverage, and the prescribed counts
bound work deterministically. Within-row dependence is permitted.

On $\mathcal A_w(\mathcal V)$, all observations at a coordinate
lie within $w/4$ of its anchor almost surely, so no fallback is
needed. The prescribed counts give \eqref{eq:exact_basic_counts}.
The orders follow from $\kappa\asymp w$ and
$\sum_h b_h\log(m/b_h)=mH$.
\end{proof}

\section{Continuation and synchronization charges}
\label{app:continuation}
\label{sec:continuation}

Use the same anchors and checking rule, but let
\[
 n_0=n(\delta/4),\qquad n_h=n(\delta b_h/(4m)),\qquad
 D=\sum_h b_h(n_h-n_0)\ge0.
\]
Reserve the same $N$ fallback observations for both policies
after the common row cap $1+\max_h n_h$; skipped cells cost
nothing. The matched isolated policy runs all $n_h$
checks at worker $h$, releasing its candidates if all local
checks pass and otherwise taking its local fallback.
The continuation barrier first runs $n_0$ checks
everywhere and exchanges all-pass bits. A global pass
releases every candidate. On failure, each worker extends
the same prefixes to $n_h$ and follows the matched isolated
policy's local decision.

\begin{proposition}[A barrier without an extra sample penalty]
\label{prop:continuation}
Both specified policies are valid on all $\mathcal V$.
Let $A$ be the event that every initial check passes, and
let $F_h$ mean that worker $h$ fails its full $n_h$-check
prefix, whether or not that prefix is acquired.
On every bounded array,
\[
 S_{\rm iso}-S_{\rm cont}
 =\ind_A\left[D+N\sum_h b_h\ind_{F_h}\right]\ge0.
\]
On $\mathcal A_w$, this difference is exactly $D$.
If a single exchange is assigned a fixed nonnegative cost
$C$ in observation units, then
$C\le D\Prb_P(A)$ suffices for
$\E_P(S_{\rm cont}+C)\le\E_P S_{\rm iso}$.
On $\mathcal A_w$, the exact break-even charge is $C=D$.
\end{proposition}

We prove Proposition~\ref{prop:continuation} for the anchor-and-check
policy with fixed check lengths. The variance construction in
Appendix~\ref{app:variance_class} uses the same continuation rule.
The proposition compares these two policies; the lower bound in
Theorem~\ref{thm:isolated_pointwise} applies to every valid isolated policy.

\paragraph{Acquisition schedule.}
At coordinate $j$, use row 1 as the anchor and rows
$2,\ldots,1+n_h$ as the full local check prefix for
its owner $h$. The initial prefix has length $n_0\le n_h$.
Set $R=1+\max_h n_h$ and reserve rows
$R+1,\ldots,R+N$ for every coordinate's fallback.
These are deterministic disjoint blocks. The policies
use exactly the same blocks under the coupling, and
no observation is charged for a skipped cell.

The isolated policy acquires the full local prefix,
then releases all candidates at a worker that passes
and acquires the reserved fallback at every coordinate
of a worker that fails. The barrier acquires every
initial prefix, exchanges local all-pass bits, and
releases globally if all pass. Otherwise it completes
each full local prefix and applies exactly the same
local release/fallback rule as the isolated policy.
All counts are capped in advance. Public phase boundaries
and silent waiting implement the construction without
additional readiness or completion messages.

\paragraph{Coverage.}
Conditional on the anchors, a false candidate passes $n(\gamma)$ checks
with probability at most $\gamma$, as in Appendix~\ref{app:basic_upper}.
Select one false candidate globally for the initial check and one per
worker for the full check, whenever such candidates exist. Erroneous
initial release requires the global candidate to pass ($\delta/4$).
Erroneous later release requires a selected local candidate to pass
its full prefix, regardless of the initial decision
($\sum_h\delta b_h/(4m)=\delta/4$). Actual fallback misses lie in the
union of misses on the reserved Hoeffding blocks ($\delta/2$).
The barrier therefore has error at most $\delta$, and isolation,
which omits the initial release, at most $3\delta/4$. Both policies
have deterministic finite caps.

\paragraph{Exact sample comparison.}
The two policies acquire identical cells on $A^c$. On $A$, the
barrier omits $D$ local checks and the $N$ fallback observations
at every coordinate of workers whose full prefixes would fail.
This gives the pathwise identity. On $\mathcal A_w$, all checks
pass almost surely, so the saving is $D$.

Charging $C$ for the exchange gives expected net saving
\[
 D\Prb_P(A)+N\sum_h b_h\Prb_P(A\cap F_h)-C.
\]
Dropping the nonnegative second term gives the sufficient condition.
On $\mathcal A_w$ the net saving is exactly $D-C$.

\paragraph{Bernoulli sample-cost profile.}
Take singleton ownership and independent, identically
distributed Bernoulli$(p)$ coordinates. Write
$n_1=n(\delta/(4m))$ and
\[
 q_i(p)=(1-p)^{n_i+1}+p^{n_i+1},\qquad i\in\{0,1\}.
\]
Since $w/4<1$, a check passes exactly when it equals
the anchor; $q_i$ is therefore the probability that an
anchor and its $n_i$ checks are all equal.
A full pass implies an initial pass.
Independence across coordinates gives
\[
 \Prb_P(A)=q_0(p)^m,\qquad
 \Prb_P(A\cap F_j)=[q_0(p)-q_1(p)]q_0(p)^{m-1}.
\]
Consequently,
\[
 \E_P(S_{\rm iso}-S_{\rm cont})
 =m(n_1-n_0)q_0(p)^m
  +Nm[q_0(p)-q_1(p)]q_0(p)^{m-1}.
\]
The expected saving is continuous in $p$.
At $p=0$ or $1$ it equals $m(n_1-n_0)$.
At $p=1/2$, $q_i=2^{-n_i}$, so the early-release
probability is $2^{-mn_0}$. Shared release is consequently rare at
$p=1/2$. The shared policy's sample count remains bounded by that
of its matched isolated comparator.

\section{A finite separation from every isolated policy}
\label{app:finite_endpoint}

\subsection{A finite comparison}
\label{sec:finite_separation}

Deterministic endpoint laws permit explicit finite bounds on the
validation cost. The following theorem compares a specified barrier
policy with every valid isolated policy, including procedures that
reanalyze all records jointly at termination.

\begin{theorem}[Finite separation at deterministic endpoints]
\label{thm:finite_separation}
Let $m=g=256$, $w=1/16$, and $\delta=1/32$.
For either $\mathcal C=\mathcal B$ or $\mathcal V$, there is
one fixed one-barrier policy $\pi_{\rm end}$ valid on $\mathcal C$ such
that, for every law $P_x$ concentrated at
$x\in\{0,1\}^{256}$,
\[
 S_{\pi_{\rm end}}=17152\quad\text{almost surely},\qquad
 \E_{P_x}S_\pi>32768
\]
for every $\pi\in\Pi_{\rm iso}(\mathcal C)$.
Adding any synchronization charge $0\le c_{\rm sync}\le15616$
to the barrier cost preserves a strict advantage.
\end{theorem}

The barrier takes one anchor and $66$ checks per coordinate.
An endpoint anchor proposes $[0,w]$ or $[1-w,1]$; every check
must equal that endpoint. Interior anchors or failed checks
trigger a fresh Hoeffding fallback. The procedure is valid
at every bounded law, and the endpoint vector is unknown to
it. At the laws in the theorem, fallback is never needed.

\begin{table}[t]
\centering
\begin{tabular}{lr}
\hline
Guarantee at the deterministic endpoint laws & Expected total observations\\
\hline
Specified barrier policy & $17{,}152$\\
Lower bound for every valid isolated policy & $>32{,}768$\\
Specified isolated endpoint policy & $38{,}912$\\
\hline
\end{tabular}
\caption{A finite sample-cost separation at $m=256$,
$w=1/16$, and $\delta=1/32$.
The first and last rows are attained by fixed procedures valid over
all bounded laws. The middle row is a universal lower bound.}
\label{tab:endpoint_scaling}
\end{table}

Table~\ref{tab:endpoint_scaling} places the isolated optimum
between a universal converse and an explicit construction.
The universal saving exceeds $15{,}616$ observations, or
$47\%$ of any finite isolated expected cost.
The last row uses $151$ checks per coordinate and gives a
separate exact paired saving of $21{,}760$.
The proof below uses a global affine bound on the joint decoding
probability and derives the sample counts and coverage guarantees.

The pointwise converse can be sharpened at deterministic endpoint
laws without changing the policy class. Write $P_x$ for the law
concentrated at $x\in\{0,1\}^m$, with one coordinate per worker,
and put $d_w=-\log(1-w)$.

\begin{proposition}[Explicit endpoint converse]
\label{prop:endpoint_converse}
For either validity class $\mathcal C=\mathcal B$ or $\mathcal V$,
every valid isolated policy, every $x\in\{0,1\}^m$, and every
$\delta<\epsilon<1$ satisfy
\[
 \E_{P_x}S\ge
 \left(1-\frac{\delta}{\epsilon}\right)
 \frac{m}{d_w}
 \left[\log\frac{m}{-2\log(1-\epsilon)}\right]_+ .
\]
Here $[z]_+=\max\{z,0\}$. The expectation includes the shared seed.
\end{proposition}

\begin{proof}
An infinite baseline expectation already satisfies the claim.
Fix $p\in(w,1)$. At coordinate $j$, a fair hidden bit $B_j$
selects either the constant value $x_j$ or independent replacement
by $1-x_j$ with probability $p$ per replicate. For each fixed bit
vector the resulting law has independent coordinates and is IID
across replicates, hence belongs to either validity class.
Its two possible means at coordinate $j$ are separated by $p>w$.
A collection of width-$w$ intervals that covers every mean
therefore determines every bit correctly.

Condition on the shared seed. The baseline array is constant.
If none of coordinate $j$'s replacement masks hits a queried
index in its baseline record, induction reproduces that entire
record through stopping. The two conditional record laws have
overlap at least
\[
 \alpha_j=(1-p)^{T_j},
\]
where $T_j$ is the baseline count, which may depend on the seed.
Isolation makes these hidden-bit experiments conditionally
independent. The complete-record decoding argument of
Appendix~\ref{app:record_converse} consequently gives
\[
 1-\delta
 \le \E_{P_x}\prod_{j=1}^m(1-\alpha_j/2)
 \le \E_{P_x}e^{-K/2},
 \qquad K=\sum_j\alpha_j.
\]
The decoder uses the complete records and permits arbitrary final
joint analysis. Almost-sure return under every validity law and
Fubini justify the stopped experiments for this finite alternative
family, even if expected work is infinite under some alternatives.

Since $\E(1-e^{-K/2})\le\delta$, Markov's inequality shows that
with probability at least $1-\delta/\epsilon$,
\[
 K\le k_\epsilon:=-2\log(1-\epsilon).
\]
Writing $d_p=-\log(1-p)$, Jensen's inequality gives
$K\ge m\exp(-d_pS/m)$ at each seed. On this event,
\[
 S\ge\frac{m}{d_p}\left[\log(m/k_\epsilon)\right]_+ .
\]
Taking expectations proves the displayed bound with $d_p$.
It holds for every $p>w$, so taking the scalar limit $p\downarrow w$
proves the claim. Only the scalar coefficient changes in this limit;
the baseline expectation remains fixed.
\end{proof}

\paragraph{One barrier with an endpoint check.}
The following fixed procedure is valid on every bounded law, with
$x$ unknown. At coordinate $j$, acquire
$c_j=X_{j,1}$. If $c_j=0$, propose $[0,w]$; if $c_j=1$, propose
$[1-w,1]$. An interior anchor makes that coordinate fail.
Choose a deterministic integer
\[
 n\ge\frac{\log(2/\delta)}{d_w},
\]
and acquire rows $2,\ldots,n+1$ at every coordinate, including
ones with interior anchors. A coordinate passes if its anchor
is an endpoint and all $n$ checks equal that anchor. Each worker
sends its pass bit and receives their conjunction. On a joint
pass, return the proposed intervals. Otherwise acquire
\[
 N=\left\lceil\frac{2}{w^2}\log\frac{4m}{\delta}\right\rceil
\]
fresh observations per coordinate from rows $n+2,\ldots,n+N+1$
and return clipped radius-$w/2$ intervals around those means.
All phases have deterministic finite caps and public boundaries.

To verify coverage, condition on the complete anchor vector.
If a proposed endpoint interval is false, its mean is at distance
greater than $w$ from its anchor. For $c\in\{0,1\}$,
\[
 |\theta-c|=\E|X-c|\le\Prb\{X\ne c\}.
\]
Thus the probability that this false candidate passes all checks
is at most $(1-w)^n\le\delta/2$. If any candidate is false,
select one such coordinate using only the means and anchors.
A false joint release requires its pass; there is no union over
coordinates. An interior anchor precludes joint release.
This argument permits arbitrary dependence within a replicate.

The fallback interval at each coordinate is defined on its
prescribed latent block even when that block is not acquired.
Hoeffding and a union bound give probability at most $\delta/2$
for any latent fallback miss. Actual fallback misses are contained
in those events. The procedure is therefore valid and returns
after finitely many queries under every law in $\mathcal V$,
and hence under every law in $\mathcal B$.
At every $P_x$ all anchors and checks agree, so its total cost
is exactly $m(1+n)$.

\paragraph{Refined finite lower bound.}
For $m=256$, retain the product in the proof of
Proposition~\ref{prop:endpoint_converse}. Put $d_p=-\log(1-p)$
for $p>w$ and
\[
 f(t)=(1-e^{-t}/2)^{256},\qquad t\ge0.
\]
Concavity of $\log(1-e^{-t}/2)$ gives, at every seed,
\[
 \prod_{j=1}^{256}(1-e^{-d_pT_j}/2)
 \le f(d_pS/m),\qquad
 1-\delta\le\E_{P_x}f(d_pS/m).
\]
We use a global affine majorant of $f$; $f$ itself is not
globally concave. Writing $r=e^{-t}/2$,
\[
 f''(t)=256r(1-r)^{254}(256r-1).
\]
Thus $f$ is convex up to $a=7\log2$ and concave thereafter.
At $t_*=12\log2$, define
\[
 f_*=(1-1/8192)^{256},\qquad
 b=\frac1{32}(1-1/8192)^{255},\qquad
 \ell(t)=f_*+b(t-t_*).
\]
The tangent $\ell$ majorizes $f$ on $[a,\infty)$ by concavity.
Bernoulli's inequality and $\log2<25/36$ give
\[
 \ell(0)\ge\frac{31}{32}-\frac{12\log2}{32}
 >\frac{17}{24}>2^{-256}=f(0).
\]
On $[0,a]$, $\ell-f$ is concave and nonnegative at both
endpoints, proving $\ell\ge f$ everywhere.

Take $\delta=1/32$. For finite expected work,
\[
 \E_{P_x}S\ge\frac{m}{d_p}\,\beta,\qquad
 \beta=t_*-\frac{f_*-31/32}{b}.
\]
The second-order Taylor bound for $(1-u)^{256}$ and
Bernoulli's inequality give
\[
 0\le f_*-\frac{31}{32}
 \le {256\choose2}\frac1{8192^2}<\frac1{2048},
 \qquad
 b\ge\frac1{32}\left(1-\frac{255}{8192}\right)
 >\frac{31}{1024}.
\]
The Taylor bound follows from the nonpositive third
derivative on $[0,1]$. Consequently
$\beta>12\log2-1/62$.

For the numerical comparisons here and in Appendix~\ref{app:two_worker},
write $d=\log(16/15)$. The first two terms of the series for
$-\log(1-1/16)$ give the lower bound on $d$ below, and the first
three terms of the alternating series for $\log(1+1/15)$ give
the upper bound. For $\log2=2\sum_{\ell\ge0}3^{-(2\ell+1)}/(2\ell+1)$,
use the first three terms for the lower bound and bound the tail after
two terms by a geometric series for the upper bound. Thus
\[
 \frac{33}{512}<d<\frac{1307}{20250},\qquad
 \frac{842}{1215}<\log2<\frac{25}{36}.
\]
In particular, $12\log2-1/62>128d$ and $66d>\log64$. Taking the
scalar limit $p\downarrow w$ gives
$\E_{P_x}S\ge m\beta/d>128m=32{,}768$. The barrier takes $66$
checks and one anchor, costing $67m=17{,}152$ at each endpoint law.
The strict gap exceeds $61m=15{,}616$, which proves the bound
with the stated synchronization charge.

\paragraph{Isolated construction.}
Use the endpoint anchor and check rule locally at every worker,
with no feedback, and set
\[
 n_{\rm iso}
 =\left\lceil\frac{\log(2m/\delta)}{d_w}\right\rceil,\qquad
 N=\left\lceil\frac{2}{w^2}\log\frac{4m}{\delta}\right\rceil.
\]
Every worker takes one anchor and $n_{\rm iso}$ checks, including
when its anchor is interior. It returns its endpoint candidate
on a local pass and otherwise takes the next $N$ observations
for a clipped radius-$w/2$ fallback interval.
The fallback block is prescribed whether or not it is acquired.
This is the active endpoint construction used in the proof
of Corollary~\ref{cor:endpoint_constant}, with its active-branch
error allowance set to $\delta$ and with no zero-observation
random branch.

For each false endpoint candidate, conditioning on the anchors
gives a local pass probability at most
$(1-w)^{n_{\rm iso}}\le\delta/(2m)$.
A union bound over coordinates therefore controls all false
local releases by $\delta/2$.
Hoeffding gives failure probability at most $\delta/(2m)$
for each prescribed latent fallback interval; a second union
bound controls actual fallback misses by $\delta/2$.
Dependence within each replicate is permitted.
Each worker's acquisition and stopping use only local
observations, and the query cap is deterministic.
Thus the policy is isolated and valid over all of $\mathcal V$,
hence also over $\mathcal B$.
At every deterministic endpoint law, its exact cost is
$m(1+n_{\rm iso})$.

The logarithm bounds above give $150d<14\log2<151d$, so
$n_{\rm iso}=151$. The isolated count is $152m=38{,}912$,
and the specified barrier saves $85m=21{,}760$ against this procedure.

For a fixed additive observation-equivalent barrier charge
$c_{\rm sync}\ge0$, the two specified procedures have costs
$67m+c_{\rm sync}$ and $152m$ at $P_x$.
Their exact tie occurs at $c_{\rm sync}=85m$.
The universal isolated lower bound gives the sufficient
condition $c_{\rm sync}\le61m$ for a strict advantage over
every valid isolated policy.

The same barrier costs $67m$ at $P_x$ for every $m$ with
$w=1/16$ and $\delta=1/32$. For $m=2^k$, applying
Proposition~\ref{prop:endpoint_converse} with $\epsilon=1/4$,
$2\log(4/3)<3/5$ and $d_w<13/200$ gives
\[
 \frac{\E_{P_x} S_\pi}{m}
 > \frac78\frac{200}{13}\left(\frac{69k}{100}+\frac12\right)
 \qquad(\pi\in\Pi_{\rm iso}(\mathcal C)).
\]
Here $\log2>69/100$ and $\log(5/3)>1/2$, the latter by strict
convexity of $1/x$ integrated over $[1,5/3]$. These bounds exceed
$118$ and $155$ per coordinate at $m=4096$ and $m=65536$.

\begin{corollary}[The sharp leading endpoint constant]
\label{cor:endpoint_constant}
Fix $w\in(0,1/16]$ and $\delta\in(0,1/20]$, and let
$m\to\infty$ with one coordinate per worker. For either
validity class $\mathcal C=\mathcal B$ or $\mathcal V$,
\[
 \mathfrak C_{\rm iso}(P_x;\mathcal C)
 =\left(\frac{1-\delta}{-\log(1-w)}+o(1)\right)m\log m
 \qquad\text{uniformly over }x\in\{0,1\}^m.
\]
One sequence of isolated policies valid on all $\mathcal C$ attains
the upper bound at every endpoint vector.
\end{corollary}

\begin{proof}
For sufficiently large $m$, choose
$\epsilon_m=1-1/\log m$ in
Proposition~\ref{prop:endpoint_converse}. Then
$k_{\epsilon_m}=2\log\log m$,
$1-\delta/\epsilon_m\to1-\delta$, and
$\log(m/k_{\epsilon_m})/\log m\to1$. This gives the
claimed lower leading constant uniformly in $x$.

For the upper bound and sufficiently large $m$, set
$\alpha_m=1/\log m<\delta$. For the finitely many
remaining sizes, use any valid fixed-sample policy.
Use the shared seed to select a branch with probability
\[
 q_m=\frac{\delta-\alpha_m}{1-\alpha_m}.
\]
On that branch, take no observations and return $[0,w]$
at every coordinate. Otherwise, run the endpoint
anchor/check procedure independently at every worker,
using
\[
 n_m=\left\lceil
        \frac{\log(2m/\alpha_m)}{d_w}
      \right\rceil,\qquad
 N_m=\left\lceil
        \frac{2}{w^2}\log\frac{4m}{\alpha_m}
      \right\rceil .
\]
Each worker takes one anchor and $n_m$ fresh checks.
It returns the endpoint candidate on its own pass,
and otherwise acquires the next $N_m$ observations
for its clipped radius-$w/2$ fallback interval.
The candidate error at each worker is at most
$\alpha_m/(2m)$, by the endpoint-check argument above.
The prescribed fallback miss has the same upper bound.
A union bound over the $m$ workers shows that this
active branch has family error at most $\alpha_m$
under every bounded law. The total error is at most
$q_m+(1-q_m)\alpha_m=\delta$; both branches return
intervals of width at most $w$ within a deterministic
finite query cap. The shared branch choice is
independent of all observations, so the policy is
isolated.

At every $P_x$, no active-branch check fails. Expected
work is consequently
\[
 (1-q_m)m(1+n_m)
 =\frac{1-\delta}{1-\alpha_m}\,m(1+n_m).
\]
Now $\log(2m/\alpha_m)=\log m+\log(2\log m)$,
so division by $m\log m$ gives the claimed upper
constant. The cost is the same at every endpoint
vector, proving uniformity.
\end{proof}

The construction allocates part of the family error allowance to a
zero-observation branch and attains the sharp leading constant in
the policy class with shared randomness. The finite policies in
Table~\ref{tab:endpoint_scaling} use deterministic sample counts
at endpoint laws.

\section{Proof for partial feedback}
\label{app:directed_feedback}

Fix before sampling a subset $U$ of workers that cannot receive
data-dependent feedback during acquisition. These workers may
send arbitrary messages, including streaming their complete
observations. Each one's query and stopping decisions remain
functions only of its own observed values and the data-independent
shared seed. Incoming timing, acknowledgments, backpressure, global cancellation, or
relaunch commands that change those decisions are feedback and
are excluded at these workers.

Workers outside $U$ and a coordinator may exchange arbitrary
messages for arbitrarily many rounds and use all uploads from
$U$ to choose further queries outside $U$. Ownership is fixed:
they cannot query a coordinate owned by a worker in $U$.
All records may be pooled at termination. Every source of
data-independent randomness is included in the seed.
The acquisition and message maps are measurable and causal,
as in Appendix~\ref{app:formal_model}.
Let $\Pi_U(\mathcal C)$ be the valid policies in this interface,
and use $\mathfrak C_U$ and $\mathfrak M_U$ for its pointwise
and minimax costs. Define
\[
 n=\sum_{h\in U}b_h,\qquad
 H_U=\sum_{h\in U}\frac{b_h}{n}\log\frac{n}{b_h}
 \quad(n>0),
\]
with $nH_U=0$ when $U$ is empty.

Theorem~\ref{thm:directed_feedback} gives the pointwise lower
bound and matching narrow-support order for this interface.

\begin{proof}[Proof of Theorem~\ref{thm:directed_feedback}]
Suppose first that $n>0$. In the complete-record construction,
perturb only coordinates owned by workers in $U$: independently
hide one uniformly chosen coordinate per such worker, a fair
worker bit, and replacement masks of probability $4w$.
Condition on the entire unperturbed baseline array and seed.

Each worker in $U$ still follows an isolated acquisition map.
Its baseline-record overlap is therefore
\[
 \alpha_h
 =\frac1{b_h}\sum_{j\in G_h}(1-4w)^{T_j}
 \ge\exp(-8wS_h/b_h),
 \qquad h\in U.
\]
The hidden-bit experiments for these local acquisition records
are conditionally independent. Streaming the records does not
change that fact.

The additional coordinator and recipient transcript cannot
improve decoding beyond these complete records and the
conditioning information. Indeed, every coordinate outside $U$
is unperturbed, so all values that those workers might acquire
are already fixed by the conditioned baseline array. Given the
complete local acquisition records in $U$, the baseline array,
and the seed, causally simulate each upload, each recipient query,
each observed value, and every downstream message. This reproduces
the complete system transcript. A message may change acquisition
outside $U$, but it cannot change the fixed local acquisition
maps inside $U$. Arbitrary timing or order information generated
by these maps is part of the same measurable postprocessing.
Thus the full transcript supplies no extra hidden-bit information
after those records and conditioning variables are given.

Apply the decoding and entropy argument to the workers in $U$,
using total size $n$ and weights $b_h/n$. All-law simultaneous
coverage of the full vector in particular decodes all their bits.
It follows that
\[
 \E_P\sum_{h\in U}S_h
 \ge\frac{3n}{160w}(\lambda+H_U).
\]
The alternatives remain IID bounded laws, and preserve coordinate
independence when required. Fubini applied to the finite alternative
family gives almost-sure return without requiring finite expected work
under the alternatives.

Independently, serializing the whole interface under a fully
informed controller and applying the one-group converse yields
\[
 \E_P S\ge\frac{3m\lambda}{160w}.
\]
Taking the larger of these two bounds proves the claimed
$3(m\lambda+nH_U)/(320w)$ bound. If $n=0$, the full-controller
bound alone is stronger than required.

For the upper bound, keep each worker in $U$ as a separate
release group, and combine all workers outside $U$ into one
group if that set is nonempty. Ignore the available uploads
between those groups. Algorithm~\ref{alg:basic} gives every
group of size $c$ allowance $\delta c/(2m)$. The combined group
implements its release by one conjunction exchange among its
own workers, which the interface allows. Workers in $U$ need
no incoming messages.

Let $H'$ be the entropy of this partition and let
$h(t)=-t\log t-(1-t)\log(1-t)$, with $h(0)=h(1)=0$.
Directly expanding the group weights gives
\[
 mH'=nH_U+mh(n/m)\le nH_U+m\log2.
\]
The narrow-support cost is
$O(m(\lambda+H')/w)=O((m\lambda+nH_U)/w)$, since
$\lambda\ge\log20$. The policy remains valid on all bounded
laws and has deterministic finite caps, exactly as in the
original construction.
\end{proof}

Under singleton ownership ($m=g$), write $r=|U|$. The theorem becomes
\[
 \mathfrak C_U(P;\mathcal C)
 \asymp\frac{m\lambda+r\log r}{w}
 \qquad(P\in\mathcal A_w(\mathcal C)),
\]
where $r\log r=0$ for $r=0$.
At fixed family confidence, attaining the fully coordinated
order $m/w$ requires and is achieved by
\[
 r\log r=O(m),
 \qquad\text{equivalently}\qquad r=O(m/\log m).
\]
For $r>\sqrt m$, $\log r\ge(\log m)/2$, while
$r\le\sqrt m$ already meets the second bound.
Consequently, leaving any fixed positive fraction of workers
without downstream feedback retains the logarithmic cost order,
even if they upload every observation and the other workers
interact without restriction. A single broadcast reaching every
worker removes this obstruction. The recipient set and its downlinks
are fixed before sampling.

Equivalently, fix at most $k$ worker downlinks that may carry
data-dependent information, including timing or message absence.
Unrestricted uploads give optimal narrow-support cost
\[
 \frac{m\lambda+(m-k)\log(m-k)}{w},
 \qquad 0\le k\le m,
\]
with $r\log r=0$ for $r=0,1$. One exchange that delivers a single bit
on each chosen downlink attains this order: the $k$ recipients form
one release group, and the rest release separately. The recipient
set is fixed before sampling; choosing it from observed data is
a separate problem.

If coordination is confined within fixed groups, the ownership
entropy is instead that of the coarsened partition
(Corollary~\ref{cor:partial_feedback}).

\paragraph{Variance classes.}
The same interface has minimax order
\[
 \mathfrak M_U(\mathcal F_\nu(\mathcal C);\mathcal C)
 \asymp
 \frac{m\lambda+nH_U}{w}+\frac{m\nu A}{w^2}.
\]
For the lower bound, combine the pointwise bound above with the
fully coordinated independent-sign learning lower bound from
Appendix~\ref{app:variance_class}; the maximum controls their
sum up to a constant. For the upper bound, apply the isolated
variance policy to the same coarsened release groups.
Its order is $m(\lambda+H')/w+m\nu A/w^2$, and the displayed
entropy identity absorbs the additional binary-entropy term.
The variance cap remains a supplied tuning input, and coverage
and finite return hold even when the actual variances exceed that cap.

\section{Further consequences of the variance bounds}
\label{sec:variance_class}

For $w^2\le\nu\le1/4$, define
\[
 \mathcal F_\nu(\mathcal C)
 =\{P\in\mathcal C:\Var_P(X_{j,1})\le\nu
       \text{ for every }j\}.
\]
Expected work is measured on this class, and validity is required
on all $\mathcal C$. The variance policy uses $\nu$ to tune its sample
allocation; coverage and finite return hold for every tuning input.
Write $A=\log(m/\delta)$ for the confidence
term for learning all means and $L=\nu A/w$ for learning cost
in units of $m/w$.

A Bernoulli variable with success probability in $(0,1)$ has support
$\{0,1\}$ even when its variance is arbitrarily small.
Theorem~\ref{thm:variance_class} separates learning noisy means from
the validation cost forced at every law.

The narrow-support class also contains random data:
$X_j=a_j+(w/4)B_j$, with independent
$B_j\sim\operatorname{Bernoulli}(1/2)$ and $0\le a_j\le1-w/4$,
has variance $w^2/64>0$ and a pointwise gain growing as $\log g$
at fixed $w,\delta$ and equal worker sizes. Its support is still
narrower than the target width.

\begin{table}[tbp]
\centering
\small
\begin{tabular}{p{4.3cm}p{2.1cm}cc}
\hline
Work class & Tuning input & Isolation & One exchange\\
\hline
Support diameter $\le w/4$ & None & $\lambda+H$ & $\lambda$\\
Variance $\le\nu$ at every coordinate & Supplied $\nu$ &
$\lambda+H+L$ & $\lambda+L$\\
\hline
\end{tabular}
\caption{Optimal sample-cost orders in units of $m/w$, with
$L=\nu\log(m/\delta)/w$. Both procedures retain coverage over all
bounded laws; one exchange matches full coordination. The rows give
pointwise orders on unknown narrow supports
(Corollary~\ref{cor:barrier}) and minimax orders for the variance class
(Theorem~\ref{thm:variance_class}). The pilot/CS policy in
Section~\ref{sec:experiment} has separate finite mixed-law guarantees
(Propositions~\ref{prop:finite_mixed_controls} and~\ref{prop:bernoulli_release}).}
\label{tab:guarantee_map}
\end{table}

An independent Bernoulli-sign family establishes the minimax
learning term $m\nu A/w^2$. Each upper bound uses one $\nu$-tuned
policy throughout
the class (Appendix~\ref{app:variance_class}).

\paragraph{Dependence on variance.}
In units of $m/w$, coordinated validation costs $\lambda$,
isolation adds $H$, and worst-case learning costs $L=\nu A/w$.
When $L\le\lambda$, learning is absorbed by coordinated
validation. The pointwise orders on the whole variance class
are then $m(\lambda+H)/w$ and $m\lambda/w$
(Corollary~\ref{cor:low_variance_pointwise}).
This includes Bernoulli marginals with $0<p_j\le\nu$:
the policy uses the supplied cap $\nu$ with unknown $p_j$.

\paragraph{Uniform improvement over the best isolated policy.}
\label{sec:learning_regime}
A growing advantage remains possible when learning costs exceed
coordinated validation costs. The uniform upper bound and pointwise converse
give, for one barrier policy $\pi_{\rm bar}$ and a universal $C$,
\[
 \sup_{P\in\mathcal F_\nu(\mathcal C)}
 \frac{\E_P S_{\pi_{\rm bar}}}
      {\mathfrak C_{\rm iso}(P;\mathcal C)}
 \le C\,\frac{\lambda+L}{\lambda+H}.
\]
The denominator allows a different isolated policy valid on
$\mathcal C$ at each law. In the intermediate window
\[
 \lambda\ll L\ll H,\qquad\text{equivalently}\qquad
 \frac{w\lambda}{A}\ll\nu\ll\frac{wH}{A},
\]
the ratio tends to zero uniformly; $x\ll y$ means
$x/y\to0$ along admissible sequences.
Appendix~\ref{app:learning_sequence} gives an explicit sequence in
this intermediate regime, with standard deviations much larger
than $w$. Learning dominates coordinated validation, while isolated
validation dominates learning. Theorem~\ref{thm:finite_separation} gives
a separate comparison with explicit finite constants.

The minimax ratio is of order $1+H/(\lambda+L)$.
It is bounded when $\nu\ge w$ and for fixed $w,\nu>0$.
At unrestricted noise all interfaces cost $\Theta(mA/w^2)$
(Appendix~\ref{app:unstructured_noise}).

\paragraph{Variance-tuned construction.}
A median-of-means pilot proposes intervals; fresh one-sided
checks validate them. Fixed caps and a reserved fallback
ensure validity over all bounded laws for every supplied cap.
The isolated worker uses allowance $\delta b_h/(4m)$.
The barrier first checks at $\delta/4$ and exchanges all-pass
bits. On failure, workers extend the same streams to their
isolated checks and decide locally whether to fall back.
The error allowances are $\delta/4$ for initial release,
$\delta/4$ for later releases, and $\delta/2$ for fallback.

This specified pair satisfies $S_{\rm bar}\le S_{\rm iso}$
on the same array and seed: failure produces the isolated
observations, while success uses a subset.
The ratio above compares with the best valid isolated policy.
Appendix~\ref{app:variance_class} gives the construction and proof.

\paragraph{Alternative coverage and observation models.}
Requiring only marginal coverage gives order $m\lambda/w$ on
$\mathcal A_w$ for every interface
(Proposition~\ref{prop:marginal_boundary}). Supplying narrow support
as a validity promise reduces the cost to one observation per
coordinate; supplying a variance promise gives the learning-only
minimax rate (Proposition~\ref{prop:promised_variance}).
If one trial reveals a worker's full local block of metrics,
Appendix~\ref{app:block_pricing} gives the block-query rates.
A continuation policy that resumes a specified isolated computation
after a failed shared check never exceeds its sample count
(Proposition~\ref{prop:continuation}).

\section{Proof of the variance-class bounds}
\label{app:variance_class}

\begin{corollary}[Pointwise separation without narrow supports]
\label{cor:low_variance_pointwise}
Suppose $w^2\le\nu\le1/4$ and $\nu A\le w\lambda$.
At every $P\in\mathcal F_\nu(\mathcal C)$, for
$\mathcal C=\mathcal B$ or $\mathcal V$,
\[
 \mathfrak C_{\rm iso}(P;\mathcal C)\asymp\frac{m(\lambda+H)}w,
 \qquad
 \mathfrak C_{\rm bar}(P;\mathcal C)\asymp
 \mathfrak C_{\rm full}(P;\mathcal C)\asymp\frac{m\lambda}w.
\]
For each fixed tuning cap $\nu$, the policies of
Theorem~\ref{thm:variance_class} attain these bounds throughout
the class while remaining valid on all $\mathcal C$.
\end{corollary}

We prove Theorem~\ref{thm:variance_class}.
The favorable class $\mathcal F_\nu(\mathcal C)$ consists of
laws in $\mathcal C$ with every marginal variance at most
$\nu$; validity is still required on all $\mathcal C$.
For worker sizes $b_h$ summing to $m$, let
$H=\sum_h(b_h/m)\log(m/b_h)$.
Throughout, $0<w\le1/16$, $0<\delta\le1/20$,
$w^2\le\nu\le1/4$,
\[
 \lambda=\log(1/\delta),\qquad
 A=\log(m/\delta),\qquad
 V=\frac{\nu}{w^2}+\frac1w=\frac{\nu+w}{w^2}.
\]
All logarithms are natural. A query reveals and charges one
previously unqueried scalar observation. All row indices below
are fixed before sampling. Observations in different replicate
rows are independent; coordinates in a row may be dependent.

The upper policies combine a uniformly valid fallback with pilot
estimates and two one-sided product tests. Their coverage arguments
use fixed replicate streams and latent fallback intervals to control
errors under data-dependent branch selection. The variance cap
enters the expected-work analysis of the pilot, validation,
continuation, and fallback phases. An independent-sign family gives
the minimax learning lower bound, and the pointwise converse gives
the validation lower bound.

\subsection{A uniformly valid fallback with variance-dependent work}

We first construct a coordinatewise fallback. Its parameters
may depend on $\nu$, but its coverage holds for every bounded
marginal law. At stage $k\ge0$, put
\[
\begin{gathered}
 n_0=\lceil2048VA\rceil,\qquad n_k=2^kn_0,\\
 \epsilon_k=\frac{\delta}{m2^{k+2}},\qquad
 t_k=\log(4/\epsilon_k)=A+(k+4)\log2.
\end{gathered}
\]
Since $A\ge\log20>4\log2$, induction gives
$t_k\le2^{k+1}A$. Consequently
\[
 n_k\ge1024Vt_k
       =\frac{1024(\nu+w)t_k}{w^2}.
\]
Let
\[
 J=\min\{k\ge0:n_k\ge256t_k/w^2\}.
\]
This is a finite deterministic integer, because
$t_k/n_k\to0$.

Use fresh, disjoint deterministic blocks at different stages.
Within stage $k$, use $2n_k$ observations for independent pairs
and a further $n_k$ observations for an empirical mean
$\overline X_k$. Define
\[
 U_{k,i}=\frac{(X_{k,2i}-X_{k,2i-1})^2}{2},\qquad
 \overline U_k=\frac1{n_k}\sum_{i=1}^{n_k}U_{k,i},
\]
\[
\begin{aligned}
 \widehat v_k^{\,\rm up}
 &=4\overline U_k+\frac{2t_k}{n_k},\\
 r_k&=\sqrt{\frac{2\widehat v_k^{\,\rm up}t_k}{n_k}}
                 +\frac{2t_k}{3n_k}.
\end{aligned}
\]
The pair observations and the mean observations are disjoint.
Stop at the first stage with $r_k\le w/2$, and report
$[\overline X_k-w/2,\overline X_k+w/2]\cap[0,1]$.
Every observation in each completed stage is charged, including
unsuccessful stages. The stage-$k$ charge is $3n_k$.

\paragraph{Coverage on all bounded laws.}
Write $\theta=\E X$ and $v=\Var(X)$ for the actual marginal
law; here $v$ need not be at most $\nu$.
We have $0\le U_{k,i}\le1/2$ and $\E U_{k,i}=v$.
Convexity and the endpoint chord give
\[
 \E e^{-2U_{k,i}}
 \le1-2(1-e^{-1})v\le e^{-v},
\]
because $2(1-e^{-1})>1$. Markov's inequality therefore yields
\[
 \Prb\{\overline U_k\le v/4\}
 \le e^{-n_kv/2}.
\]
If $v>4\overline U_k+2t_k/n_k$, then
$v>2t_k/n_k$ and $\overline U_k<v/4$. Thus
\[
 \Prb\{v>\widehat v_k^{\,\rm up}\}\le e^{-t_k}.
\]
The two-sided Bernstein inequality for bounded observations
also gives
\[
 \Prb\left\{|\overline X_k-\theta|>
        \sqrt{\frac{2vt_k}{n_k}}+\frac{2t_k}{3n_k}\right\}
 \le2e^{-t_k}.
\]
On the complement of these two exceptional events, stopping
at stage $k$ implies $|\overline X_k-\theta|\le r_k\le w/2$.
The probability of a miss attributed to this stage is at most
$3e^{-t_k}\le\epsilon_k$.
Define every stage from its latent reserved block whether or
not it is acquired. A union bound, without conditioning on
the selected stage, gives
\[
 \sum_{j=1}^m\sum_{k=0}^{J}\epsilon_k
 \le m\sum_{k=0}^{\infty}\frac{\delta}{m2^{k+2}}
 =\frac{\delta}{2}.
\]
This bound allows arbitrary dependence between coordinates.

\paragraph{Finite return.}
Let $x_k=t_k/n_k$. Since $\overline U_k\le1/2$,
\[
 r_k\le2\sqrt{x_k+x_k^2}+\frac23x_k.
\]
At stage $J$, $x_J\le w^2/256\le1$, so
\[
 r_J\le4\sqrt{x_J}+\frac23x_J
 \le\frac w4+\frac{w^2}{384}<\frac w2.
\]
Thus the fallback always stops by $J$. Its deterministic
query cap is
$3\sum_{k=0}^{J}n_k=3n_0(2^{J+1}-1)$ on every bounded law.

\paragraph{Favorable tail and expected work.}
Now suppose $v\le\nu$. Since
$\Var(U_{k,i})\le\E U_{k,i}^2\le v/2\le\nu/2$
and $|U_{k,i}-v|\le1/2$, Bernstein's inequality gives
\[
 \Prb\{\overline U_k>2\nu+w\}
 \le \exp\left(
      -\frac{n_k(\nu+w)^2}{\nu+(\nu+w)/3}\right)
 \le \exp\left(-\frac34n_k(\nu+w)\right).
\]
On the complementary event,
$\widehat v_k^{\,\rm up}\le8\nu+4w+2x_k$, and hence
\[
\begin{aligned}
 r_k
 &\le4\sqrt{(\nu+w)x_k}+\frac83x_k\\
 &\le\frac w8+\frac{w^2}{384(\nu+w)}
 \le\frac w8+\frac w{384}<\frac w2.
\end{aligned}
\]
If $K$ is the selected stage, the event $\{K>k\}$ is contained
in the latent event that stage $k$ fails its radius check.
For $0\le k<J$,
\[
 \Prb\{K>k\}
 \le \exp\left(-\frac34 n_k(\nu+w)\right)
 \le \exp(-1536\,2^k A),
\]
where we used
$n_k\ge2048\,2^k(\nu+w)A/w^2$ and $\nu+w\ge w$.
Writing $T=3\sum_{i=0}^K n_i$ for the actual fallback work,
\[
 \E T
 \le3n_0+6n_0\sum_{k=0}^{J-1}
                      2^k e^{-1536\,2^k A}
 =O(n_0)=O(VA).
\]
For example, $2^k\ge k+1$ bounds the displayed series by
$e^{-1536A}/(1-2e^{-1536A})$, a universal constant.
The bound follows from latent stage-failure events and therefore
accounts for the data-dependent stopping stage.

\subsection{Pilots, sign checks, and the two interfaces}

Set
\[
\begin{gathered}
 \alpha=\beta=\frac{\lambda}{256mA},\qquad
 q=\left\lceil\frac{1024\nu}{w^2}\right\rceil,\\
 K_{\rm p}=\min\{k\ge1:k\text{ odd and }
                             k\ge2\log(1/\alpha)\},
 \qquad n_{\rm p}=qK_{\rm p}.
\end{gathered}
\]
At coordinate $j$, divide the first $n_{\rm p}$ observations
into $K_{\rm p}$ consecutive blocks of size $q$.
Let $c_j\in[0,1]$ be the median of their empirical means, and
propose $I_j=[c_j-w/2,c_j+w/2]\cap[0,1]$.

For $P\in\mathcal F_\nu(\mathcal V)$, Chebyshev gives
\[
 \Prb\{|\text{one block mean}-\theta_j|>w/8\}
 \le\frac{\nu/q}{w^2/64}\le\frac1{16}.
\]
The blocks are independent at each coordinate. An inaccurate
median requires at least $(K_{\rm p}+1)/2$ bad blocks.
A union bound over subsets yields
\[
 \Prb\{|c_j-\theta_j|>w/8\}
 \le2^{K_{\rm p}}(1/16)^{K_{\rm p}/2}
 =2^{-K_{\rm p}}\le e^{-K_{\rm p}/2}\le\alpha.
\]
Let $G$ denote the event that every pilot is accurate.
Then $\Prb(G^c)\le m\alpha$, with no independence assumption
between coordinates.
Moreover,
\[
 \log(1/\alpha)
 =\log256+\log m+\log(A/\lambda)\le2A.
\]
Here $\log(A/\lambda)=\log(1+\log m/\lambda)\le\log m$ and
$\log256\le2\lambda$.
The definition of $K_{\rm p}$ gives $K_{\rm p}=O(A)$.
Since $\nu/w^2\ge1$, $q=O(\nu/w^2)$.
The total pilot charge is therefore $O(m\nu A/w^2)$.

Put
\[
 \eta=\min\left\{\frac14,\frac{w}{32\nu}\right\}.
\]
Use the two fixed sign streams
\[
 Y_{j,i}^+=X_{j,n_{\rm p}+2i-1},
 \qquad
 Y_{j,i}^-=X_{j,n_{\rm p}+2i}.
\]
For these streams form
\[
\begin{aligned}
 E_{j,n}^{+}
 &=\prod_{i=1}^n[1+\eta(c_j+w/2-Y_{j,i}^{+})],\\
 E_{j,n}^{-}
 &=\prod_{i=1}^n[1+\eta(Y_{j,i}^{-}-c_j+w/2)].
\end{aligned}
\]
Every factor is positive on every bounded array.
For an allowance $\gamma$, let $\tau_j^\pm(\gamma)$ be the
first crossing time of $1/\gamma$ by the corresponding
product, with an absent crossing assigned $+\infty$.
Set
\[
 t(\gamma)=\left\lceil
 \max\left\{
       \frac{8\log(1/\gamma)}{\eta w},
       512V\log(2/\beta)
     \right\}\right\rceil.
\]
Acquire the sign prefix through
$\min\{\tau_j^\pm(\gamma),t(\gamma)\}$.
A crossing at the cap counts as a pass.
Both signs are run, even if the first one fails.
Coordinate $j$ passes precisely when both signs cross.

For worker sizes $b_h$, take
\[
\begin{gathered}
 \gamma_0=\frac{\delta}{4},\qquad
 \gamma_h=\frac{\delta b_h}{4m},\\
 t_{\max}=\max_h t(\gamma_h),\qquad
 R=n_{\rm p}+2t_{\max}.
\end{gathered}
\]
All pilot and check queries have row index at most $R$.
Reserve the fallback stages after this common
deterministic row cap. More explicitly, let
$D_k=3\sum_{i<k}n_i$. At each coordinate, stage $k$ uses
pairs from rows
$R+D_k+2i-1,R+D_k+2i$ for $1\le i\le n_k$,
and uses rows
$R+D_k+2n_k+1,\ldots,R+D_k+3n_k$ for its mean.
Different stages, pairs, and mean blocks are disjoint.
Skipped rows are not acquired and incur no charge.

In isolation, worker $h$ runs every local sign directly to allowance
$\gamma_h$ and the cap $t(\gamma_h)$.
If every local coordinate passes, it releases its candidates.
Otherwise every coordinate at that worker runs its reserved
fallback and reports that interval.

With one barrier, every coordinate first runs both sign prefixes at
allowance $\gamma_0$.
Each worker sends its local all-pass bit and receives their
conjunction. A global pass releases all candidates.
On global failure, each coordinate extends the same sign
streams to the full local prefixes for $\gamma_h$.
Worker $h$ then releases its candidates if all its local
coordinates pass; otherwise all its coordinates take the
same reserved fallback as in the isolated policy.

There is only one conjunction barrier.
All pilot, check, and fallback caps are deterministic and
finite. Public phase boundaries and silent waiting therefore
implement these policies without extra readiness or
completion-time signals.
Every pilot, failed check, and unsuccessful fallback stage
is charged.

\paragraph{Coverage on all bounded laws.}
Condition on the complete pilot block. Future replicate vectors
remain independent and identically distributed.
Let $\mathcal H_{\rm p}$ be generated by the seed and the complete pilot block.
For each coordinate and sign, use
$\mathcal F^\pm_{j,n}=\mathcal H_{\rm p}\vee
\sigma(Y^\pm_{j,1},\ldots,Y^\pm_{j,n})$.
If a candidate misses its mean, one of its sign factors has
conditional expectation at most one, and its product is a
nonnegative supermartingale for the filtration defined above. Ville's
inequality bounds the latent crossing probability at $1/\gamma$ by $\gamma$.
This filtration contains the pilot block and the coordinate's
fixed sign stream. A false release is contained in the selected
coordinate's latent crossing event, so the fixed-stream
supermartingale suffices under dependent coordinates. Capping can
only decrease the crossing probability.

For the isolated policy, choose one false candidate in each
worker that has one, based only on the fixed means and pilots.
A false release at worker $h$ requires its chosen sign to
cross at allowance $\gamma_h$.
Summing gives candidate-release error at most
$\sum_h\gamma_h=\delta/4$.
For the barrier, an erroneous global release requires one
chosen false candidate globally to pass at allowance
$\gamma_0=\delta/4$.
Erroneous later local releases contribute at most
$\sum_h\gamma_h=\delta/4$, since each is contained in its
complete local crossing event regardless of global failure.
These unconditional crossing bounds control later releases under
data-dependent continuation.

Any actual fallback miss belongs to one of the latent
miss events over all coordinates and stages, whose union has probability
at most $\delta/2$.
Thus the isolated policy has familywise error at most
$3\delta/4$, and the barrier has error at most $\delta$,
on every law in $\mathcal V$.
Both are consequently valid on $\mathcal B$ as well.
Coverage thus holds uniformly over the actual marginal variances.

\paragraph{Pathwise sample comparison.}
Since $\gamma_h\le\gamma_0$,
$\tau_j^\pm(\gamma_h)\ge\tau_j^\pm(\gamma_0)$ and
$t(\gamma_h)\ge t(\gamma_0)$.
Each initial sign prefix is therefore contained in its
complete local prefix on every array.
On global failure, the barrier acquires exactly the isolated
policy's complete local check prefixes and makes the same
workerwise fallback decisions. Its fallback blocks and stage
outcomes are identical.
On global success it acquires a subset of the isolated
policy's observations.
Hence $S_{\rm bar}\le S_{\rm iso}$ on every latent array for
these two specified policies.

\subsection{Drift, caps, and favorable expected cost}

Fix $P\in\mathcal F_\nu(\mathcal V)$ and a complete pilot block
in $G$. For either sign at coordinate $j$, write its fresh
factor as $1+Z$ and $\chi=\log(1+Z)$.
Then
\[
 \E Z\ge\frac{3\eta w}{8},\qquad
 \E Z^2\le\eta^2\left(\nu+\frac{25w^2}{64}\right),
 \qquad |Z|<\frac12.
\]
Using $\log(1+z)\ge z-z^2$ on $|z|<1/2$,
$\eta\nu\le w/32$, and
$25\eta w^2/64\le25w/4096$, we obtain
\[
 \mu:=\E\chi
 \ge\eta w\left(\frac38-\frac1{32}-\frac{25}{4096}\right)
 \ge\frac{\eta w}{4}.
\]
As a function of its fresh bounded observation, $\chi$ is
$2\eta$-Lipschitz. Indeed, either signed increment
$c+w/2-X$ or $X-c+w/2$ is at least $-1+w/2$ for
$c,X\in[0,1]$, so its factor is at least
$1-\eta(1-w/2)\ge3/4$ when $\eta\le1/4$.
The independent-copy variance identity gives
$\Var(\chi)\le4\eta^2\nu$; its range has length at most
$2\eta$, so $|\chi-\mu|\le2\eta$.

Let $\tau$ be the uncapped crossing time for allowance
$\gamma$ and $a_\gamma=\log(1/\gamma)$.
For integer $t\ge8a_\gamma/(\eta w)$, noncrossing through
$t$ implies $\sum_{i=1}^t\chi_i<a_\gamma$ and hence a lower
deviation of at least $\eta w/8$ per observation.
Bernstein's inequality yields
\[
 \Prb\{\tau>t\mid\text{fixed accurate pilots}\}
 \le\exp\left(-\frac{tw^2}{512\nu+(32/3)w}\right)
 \le e^{-t/(512V)}.
\]
The definition of $t(\gamma)$ makes each sign fail at its
cap with probability at most $\beta/2$.
Summing this tail gives
\[
 \E[\min\{\tau,t(\gamma)\}\mid\text{fixed accurate pilots}]
 =O(V\log(1/\gamma)),
\]
since
$1/(\eta w)=\max\{4/w,32\nu/w^2\}\le32V$ and
$\log(1/\gamma)\ge\lambda>1$.
The same bound applies to the sum of the two sign lengths.

All coordinate sign caps are $O(VA)$:
$\log(1/\gamma_h)\le A+\log4=O(A)$ and
\[
 \log(2/\beta)
 =\log512+\log m+\log(A/\lambda)\le3A.
\]
Conditional on accurate pilots, the expected isolated check work is
\[
 O\left(V\sum_h b_h\log\frac1{\gamma_h}\right)
 =O(mV(\lambda+H)),
\]
because
$\sum_hb_h\log(1/\gamma_h)=m(\lambda+H+\log4)$.
Under the same condition, the initial barrier checks cost
$O(mV\lambda)$ in expectation.
The contribution of $G^c$ to either capped check phase is
$O(mVA)\Prb(G^c)=O(mV\lambda)$.

Let $F_{\rm loc}$ be the event that any latent complete local sign pair
fails, and let $F_0$ be the event that the initial global
conjunction fails. The same pilot and sign-cap union bounds
give
\[
 \Prb(F_{\rm loc}),\ \Prb(F_0)
 \le m(\alpha+\beta)=\frac{\lambda}{128A}.
\]
All additional local checks after $F_0$ cost at most
$O(mVA)$, so their expected cost is $O(mV\lambda)$.
The deterministic cap controls this contribution under arbitrary
dependence between continuation and the check counts.

For the fallback contribution, let $C_j^{\rm fb}$ be the complete
latent fallback cost at coordinate $j$, and $C_*^{\rm fb}=\sum_jC_j^{\rm fb}$.
The entire vector $(C_j^{\rm fb})_j$ is a function only of replicate
rows strictly beyond $R$, whereas $F_{\rm loc}$, $F_0$,
and every worker's selection decision are functions only of
rows at most $R$. Independence of replicate vectors implies
independence of these two collections, even under arbitrary
dependence between coordinates in one row.
Furthermore $\E C_*^{\rm fb}=O(mVA)$ by the fallback bound.
The isolated fallback cost is at most
$\ind_{F_{\rm loc}}C_*^{\rm fb}$, while the barrier fallback cost is
at most $\ind_{F_0}C_*^{\rm fb}$.
Each has expectation $O(mV\lambda)$.
The disjoint row blocks justify this factorization despite
data-dependent fallback selection.

Adding the exact pilot charge gives the uniform upper bounds
\[
 \sup_{P\in\mathcal F_\nu(\mathcal V)}\E_P S_{\rm iso}
 =O\left(m\left[\frac{\nu A}{w^2}+V(\lambda+H)\right]\right),
\]
\[
 \sup_{P\in\mathcal F_\nu(\mathcal V)}\E_P S_{\rm bar}
 =O\left(m\left[\frac{\nu A}{w^2}+V\lambda\right]\right).
\]
Since $H\le\log m$ and $\lambda+H\le A$, these are
\[
 O\left(m\left[\frac{\lambda+H}{w}+\frac{\nu A}{w^2}\right]\right)
 \quad\text{and}\quad
 O\left(m\left[\frac{\lambda}{w}+\frac{\nu A}{w^2}\right]\right).
\]

\subsection{The classwise learning lower bound}

Fix $\mathcal C\in\{\mathcal B,\mathcal V\}$ and any fully
coordinated policy valid on all $\mathcal C$.
Let $B_1,\ldots,B_m$ be independent fair signs and take,
conditional on them, independent cells
\[
 X_{j,t}=2\sqrt\nu\,Y_{j,t},\qquad
 Y_{j,t}\sim\operatorname{Bernoulli}
       \left(\frac12+\frac{3wB_j}{8\sqrt\nu}\right).
\]
Every vertex belongs to $\mathcal F_\nu(\mathcal B)$:
the support lies in $[0,1]$, the Bernoulli parameters lie
in $[1/8,7/8]$, and
\[
 \Var(X_{j,t})=\nu-\frac{9w^2}{16}\le\nu.
\]
The two possible means at coordinate $j$ differ by
$3w/2>w$. Simultaneous width-$w$ coverage therefore decodes
all signs with probability at least $1-\delta$ at every
vertex. If expected work is infinite at a vertex, the
minimax lower bound is immediate; assume it is finite at all
vertices.

Include the entire policy seed in the stopped transcript.
Conditional on this seed, query and stopping feasibility
factors are parameter-independent. Each queried cell is new.
The likelihood thus factors into coordinate likelihoods
even under adaptive global querying and nonconsecutive
indices. Write $L_j$ for the coordinate log likelihood ratio
of $B_j=+1$ against $B_j=-1$.
Under the fair product prior the posterior factors, with
coordinate Bayes errors
\[
 e_j=(1+\exp|L_j|)^{-1}.
\]
The greatest posterior probability of decoding all signs is
$\prod_j(1-e_j)$, so coverage implies
$\E_{\rm mix}\prod_j(1-e_j)\ge1-\delta$.
Writing $K_{\rm post}=\sum_je_j$ and using
$\prod_j(1-e_j)\le e^{-K_{\rm post}}$ yields
\[
 \Prb_{\rm mix}\{K_{\rm post}>10\delta\}
 \le\frac{\delta}{1-e^{-10\delta}}
 \le\frac1{10-50\delta}\le\frac2{15}<\frac14.
\]
The second inequality follows from
$1-e^{-x}\ge x-x^2/2$ and $10\delta\le1/2$.
On the complementary event Jensen's inequality gives
$\sum_j\log(1/e_j)\ge m(A-\log10)$.
Using nonnegativity outside that event and
$\log(1/e_j)\le |L_j|+\log2$,
\[
 \E_{\rm mix}\sum_j|L_j|
 \ge\frac34m(A-\log10)-m\log2.
\]

Set $a=3w/(4\sqrt\nu)\le3/4$.
The true signed one-observation log likelihood drift is
\[
 d=a\log\frac{1+a}{1-a}
 \le\frac{2a^2}{1-a}\le8a^2
 <\frac{5w^2}{\nu}.
\]
Every absolute log likelihood increment is at most $\log7$.
At a fixed vertex $B$, let $Z_j=B_jL_j$ and let $B^{(j)}$
flip only its $j$th sign.
The stopped likelihood identity
$\E_Be^{-Z_j}=1$ follows by partitioning the transcript space
by finite stopping time; both Bernoulli probabilities are
strictly positive, and the policy returns almost surely at
both vertices. Hence
$\Prb_B\{Z_j\le-u\}\le e^{-u}$ and
$\E_B(-Z_j)_+\le1$.

Let $T_j$ count queries to coordinate $j$.
Truncation at a deterministic global query count followed
by dominated convergence gives
$\E_B Z_j=d\,\E_B T_j$.
The justification is that increments are bounded by $\log7$
and $\E_BS<\infty$.
Consequently
\[
 \E_B|L_j|
 =\E_BZ_j+2\E_B(-Z_j)_+
 \le d\,\E_BT_j+2.
\]
Averaging over vertices and summing, with
$\log10<3$ and $\log2<1$, gives
\[
 \frac{5w^2}{\nu}\E_{\rm mix}S
 \ge\frac34mA-\frac{21}{4}m.
\]
For $A\ge14$ this proves
$\E_{\rm mix}S\ge3m\nu A/(40w^2)$.

For the remaining parameters, the coordinate decoder
distinguishes $B$ from $B^{(j)}$ with error at most $\delta$
under each law. Binary data processing gives
\[
 d\,\E_BT_j
 \ge \operatorname{kl}(1-\delta,\delta)
 =(1-2\delta)(\lambda+\log(1-\delta))
 \ge\lambda/2.
\]
For the last inequality one may use
$1-2\delta\ge9/10$, $\log(1-\delta)\ge-1/19$,
and $\lambda\ge\log20>2$.
Thus $\E_BS\ge m\nu\lambda/(10w^2)$.
When $A<14$, we have $A<7\lambda$; hence this is at least
$m\nu A/(70w^2)$.
The large-$A$ bound is stronger.
A mixture mean is at most the largest vertex expectation,
so taking the infimum over valid policies establishes
\[
 \mathfrak M_{\rm full}(\mathcal F_\nu(\mathcal C);\mathcal C)
 \ge\frac{m\nu}{70w^2}\log\frac m\delta.
\]
The supremum over the hypercube gives a minimax learning bound.

Finally, Theorem~\ref{thm:isolated_pointwise} supplies the
pointwise validation lower bound
$3m(\lambda+H)/(160w)$ for isolation.
Its one-acquisition-group specialization supplies
$3m\lambda/(160w)$ under full coordination.
These apply at every law in the favorable class.
Combining each validation bound with the learning minimax
bound using $\max\{x,y\}\ge(x+y)/2$ proves the asserted
lower orders. Full coordination contains the barrier, so
its lower bound also applies there.
The uniform policies above prove the matching upper orders.
Taking the ratio gives
$\Theta(1+H/[\lambda+(\nu/w)A])$.

\section{An explicit sequence for uniform asymptotic improvement}
\label{app:learning_sequence}

With $L=\nu A/w$, the uniform comparison in
Section~\ref{sec:learning_regime} bounds the single barrier
policy against the pointwise best valid isolated policy by
\[
 \sup_{P\in\mathcal F_\nu(\mathcal C)}
 \frac{\E_P S_{\pi_{\rm bar}}}
      {\mathfrak C_{\rm iso}(P;\mathcal C)}
 \le C\,\frac{\lambda+L}{\lambda+H}.
\]
Consider admissible sequences with $\lambda\ll L\ll H$.

This regime places the worst-case learning cost above coordinated
validation but below isolated validation. For an explicit sequence,
take $m=g$, fix $\delta=1/32$, choose constants $0<q<1$ and $a>q$,
and set
\[
 A=\log(m/\delta),\qquad w=A^{-a},\qquad
 \nu=A^{-(a+q)}.
\]
For sufficiently large $m$ the parameter restrictions hold,
$H=A-\lambda$, and $L=A^{1-q}$. The displayed uniform bound
is $O(A^{-q})$. This gives an improvement by a factor of order at least
$A^q$ over the best isolated policy, uniformly over the class.
The exact minimax costs, writing
$M_\iota=\mathfrak M_\iota(\mathcal F_\nu(\mathcal C);\mathcal C)$,
are
\[
 M_{\rm iso}\asymp mA^{1+a},\qquad
 M_{\rm bar}\asymp M_{\rm full}\asymp mA^{1+a-q}.
\]
The exact $\Theta(A^q)$ ratio and learning dominance are minimax
statements; the pointwise gain is a uniform lower bound.
For constant observations, the narrow-support barrier policy has a
smaller cost. Here $\nu/w^2=A^{a-q}\to\infty$, so the standard
deviation at the hardest laws can greatly exceed the target width.
The growing gap occurs along a sequence with shrinking width and variance.

\section{Partial coordination and exact counts}
\label{app:partial_feedback}

Fix a partition $\mathcal P$ of the physical workers.
For $C\in\mathcal P$, put $c_C=\sum_{h\in C}b_h$ and define
\[
 H_{\mathcal P}=\sum_{C\in\mathcal P}
       \frac{c_C}{m}\log\frac{m}{c_C}.
\]
Thus a group of coordinating workers is treated as one
owner when measuring the remaining ownership entropy.

\begin{corollary}[The remaining cost of partial coordination]
\label{cor:partial_feedback}
For $\mathcal C=\mathcal B$ or $\mathcal V$, every policy isolated
between the groups of $\mathcal P$ and valid on all $\mathcal C$
satisfies
\[
 \E_P S\ge\frac{3m}{160w}(\lambda+H_{\mathcal P})
 \qquad(P\in\mathcal C),
\]
even with unrestricted coordination inside each group.
At every $P\in\mathcal A_w(\mathcal C)$, one fixed policy attains
this order using one conjunction barrier inside each group
containing several workers.
\end{corollary}

Fix a partition $\mathcal P$ of the physical workers.
A coordination group $C$ owns $\bigcup_{h\in C}G_h$, containing
$c_C$ coordinates. Any policy permitted by the partial-coordination
interface is an isolated policy on these aggregate coordinate
sets, with unrestricted allocation inside a set.
Theorem~\ref{thm:isolated_pointwise} applies directly to these sets
and gives the stated pointwise lower bound, including under
arbitrary shared randomness and terminal reanalysis.

For the upper bound, every physical worker takes the anchors
and checks in Algorithm~\ref{alg:basic}, with
$\gamma_C=\delta c_C/(2m)$ for the group containing it.
It sends its local all-pass bit to its group's coordinator.
The coordinator broadcasts their conjunction to that group.
A passing group releases its candidates; a failing group
acquires the fixed fresh fallback block of size
$N=\lceil(2/w^2)\log(4m/\delta)\rceil$ at every local coordinate.
A group consisting of one worker performs the same decision locally.
No message, status signal, or stopping decision from another group
is used. Deterministic check counts and fallback caps allow
public phase boundaries without additional timing signals.

The coverage proof in Appendix~\ref{app:basic_upper} applies with
groups in place of workers. The allowances sum to $\delta/2$
and the latent fallback misses contribute at most $\delta/2$.
On $\mathcal A_w$, all checks pass and the exact count is
\[
 S_{\mathcal P}
 =m+\sum_{C\in\mathcal P} c_C
       \left\lceil\frac{\log(2m/(\delta c_C))}{\kappa}\right\rceil
 =m+\frac m\kappa(\lambda+\log2+H_{\mathcal P})+r_{\mathcal P},
 \qquad 0\le r_{\mathcal P}<m .
\]
In particular this is $O(m(\lambda+H_{\mathcal P})/w)$.

If $\mathcal Q$ coarsens $\mathcal P$, each coordinate's
checking allowance increases or stays the same, so
$S_{\mathcal Q}\le S_{\mathcal P}$.
Subtracting the two exact expressions gives
\[
 S_{\mathcal P}-S_{\mathcal Q}
 =\frac m\kappa(H_{\mathcal P}-H_{\mathcal Q})
   +r_{\mathcal P}-r_{\mathcal Q},
 \qquad |r_{\mathcal P}-r_{\mathcal Q}|<m.
\]
These counts compare the scalar observations acquired by the specified
procedures. Completion times also depend on worker speeds and the
communication schedule.

\section{Marginal coverage}
\label{app:marginal_boundary}

The marginal coverage requirement is
\begin{equation}
 \Prb_P\{\theta_j\in I_j\}\ge1-\delta
 \quad\text{for every }j\in[m]\text{ and every }P\in\mathcal C,
 \qquad \mathcal C\in\{\mathcal B,\mathcal V\},
 \label{eq:marginal_contract}
\end{equation}

\begin{proposition}[The marginal-coverage boundary]
\label{prop:marginal_boundary}
Every fully coordinated policy satisfying
\eqref{eq:marginal_contract} obeys, at every $P\in\mathcal C$,
\[
 \E_P T_j\ge\frac{\lambda-\log2}{8w}
       \ge\frac{\lambda}{16w}
 \quad(j\in[m]),\qquad
 \E_P S\ge\frac{m\lambda}{16w}.
\]
One fixed finite-cap isolated policy is marginally valid on all
$\mathcal V$ and uses $O(m\lambda/w)$ observations throughout
$\mathcal A_w(\mathcal V)$. Consequently, under marginal
coverage the optimal pointwise and minimax costs on unknown
narrow supports have order $m\lambda/w$ for isolation, one
barrier and full coordination.
\end{proposition}

\begin{proof}
Fix $P\in\mathcal C$ and a coordinate $j$. Choose
$e_j\in\{0,1\}$ such that $|e_j-\theta_j|\ge1/2$.
Generate the full baseline array
$U\sim P^{\otimes\mathbb N}$, the independent policy seed $Z$,
and IID masks $M_t\sim\operatorname{Ber}(4w)$ independent of
$(U,Z)$. Define a second array by replacing $U_{j,t}$ by $e_j$
when $M_t=1$ and leaving all other entries unchanged.
Its vectors are IID with a law $P^{(j)}\in\mathcal C$.
In particular, coordinate independence is preserved when
$P\in\mathcal B$; no such independence is assumed for
$P\in\mathcal V$. Its changed mean satisfies
\[
 \theta_j^{(j)}=(1-4w)\theta_j+4we_j,\qquad
 |\theta_j^{(j)}-\theta_j|\ge2w.
\]

Run the same fully coordinated policy on the two arrays using
the same seed. Almost-sure return under $P$ and $P^{(j)}$
makes both complete records and all terminal intervals
well-defined on a common probability-one set. This uses
return under both laws, but no bound on expected work under
$P^{(j)}$.

Conditional on $(U,Z)$, the complete baseline run is
deterministic. Let $Q_j(U,Z)$ be its finite set of queried
replicate indices at coordinate $j$, and put
$T_j=|Q_j|$. Consider the event
\[
 A_j=\{M_t=0\text{ for every }t\in Q_j(U,Z)\}.
\]
On $A_j$, induction over the complete global acquisition
sequence reproduces the entire baseline record on the
changed array. Given identical histories, the policy selects
the same next pair. A query at another coordinate returns an
unchanged value; a query at $j$ uses an index in $Q_j$ and
has zero mask. The next history, stopping decision and final
reports therefore agree. This argument includes adaptive
indices, observations at other coordinates of the same
replicate, and arbitrary terminal reanalysis. It does not
assume that a queried value is conditionally fresh under a
dependent baseline. The baseline array is only an object in
the coupling proof and is never supplied to the policy.

The masks are independent of $(U,Z)$, so
$\Prb(A_j\mid U,Z)=(1-4w)^{T_j}$.
On $A_j$ the two reported intervals at $j$ are identical.
An interval of length at most $w$ cannot contain both means,
which are at least $2w$ apart. Thus $A_j$ is contained in the
union of the baseline marginal miss event and the changed-law
marginal miss event. Applying \eqref{eq:marginal_contract}
separately to the two laws gives
\[
 \E_P(1-4w)^{T_j}=\Prb(A_j)\le2\delta.
\]
Since $4w\le1/4$,
$-\log(1-4w)\le4w/(1-4w)\le8w$, and hence
\[
 \E_P e^{-8wT_j}\le2\delta.
\]
If $\E_P T_j=\infty$, the claimed lower bound is immediate.
Otherwise Jensen's inequality yields
$e^{-8w\E_P T_j}\le2\delta$, proving the first bound.
The second uses $\lambda\ge\log20>2\log2$.
Summing over coordinates proves the total-work bound.
This proof applies to full coordination and thus to both
more restricted interfaces.

For the upper bound, use the anchor/check construction
separately at each coordinate, with
\[
 \gamma=\delta/2,\qquad
 n=\left\lceil\frac{\log(2/\delta)}{\kappa}\right\rceil,
 \qquad
 N_{\rm marg}=\left\lceil
          \frac2{w^2}\log\frac4\delta\right\rceil.
\]
Take an anchor at row $1$ and all $n$ checks at rows
$2,\ldots,n+1$. Release that coordinate's candidate if its
checks all pass. Otherwise acquire its fixed fallback block
at rows $n+2,\ldots,n+N_{\rm marg}+1$.

For each fixed coordinate, the false-candidate argument of
Appendix~\ref{app:basic_upper} bounds erroneous candidate
release by $\delta/2$. The latent fallback interval has miss
probability at most
$2e^{-N_{\rm marg}w^2/2}\le\delta/2$ by marginal Hoeffding.
An actual fallback miss is a subset of that latent miss;
no concentration inequality is conditioned on selection.
This proves \eqref{eq:marginal_contract} at every coordinate,
without a union bound across coordinates and without
requiring coordinate independence. The rule is isolated
and has deterministic cap $m(1+n+N_{\rm marg})$.
On narrow supports every check passes almost surely, so its
work is exactly $m(1+n)=O(m\lambda/w)$.
The pointwise lower bound and this one uniform upper policy
establish all stated pointwise and minimax orders.
\end{proof}

\section{Estimation under a promised variance cap}
\label{app:promised_variance}

\begin{proposition}[A promised variance cap]
\label{prop:promised_variance}
For $\mathcal C=\mathcal B$ or $\mathcal V$ and
$w^2\le\nu\le1/4$, if validity is required only on
$\mathcal F_\nu(\mathcal C)$, then
\[
 \mathfrak M_a(\mathcal F_\nu(\mathcal C);
                    \mathcal F_\nu(\mathcal C))
 \asymp \frac{m\nu A}{w^2},
 \qquad a\in\{{\rm iso},{\rm bar},{\rm full}\}.
\]
\end{proposition}

We prove Proposition~\ref{prop:promised_variance}. Here the width,
simultaneous-coverage target, acquisition interfaces and
requirement of almost-sure return are unchanged, but coverage and
return are required only on $\mathcal F_\nu(\mathcal C)$.
The cap $\nu$ is now a correct assumption supplied to the policy.

For an isolated upper bound, let
\[
 r=\left\lceil\frac{32\nu}{w^2}\right\rceil,\qquad
 k=\min\{q\ge8A:q\text{ is an odd positive integer}\}.
\]
At each coordinate take $k$ disjoint, predetermined blocks of $r$
observations, and let $M_j$ be the median of the $k$ block means.
Return $[M_j-w/2,M_j+w/2]\cap[0,1]$. For each block, Chebyshev's
inequality gives
\[
 \Prb_P\{|\overline X_j-\theta_j|>w/2\}
 \le\frac{4\nu}{rw^2}\le\frac18
 \qquad(P\in\mathcal F_\nu(\mathcal C)).
\]
Blocks at one coordinate are independent because they use distinct
replicate rows. The median can deviate by more than $w/2$ only
if at least half the blocks do, so Hoeffding's inequality yields
\[
 \Prb_P\{|M_j-\theta_j|>w/2\}
 \le \exp\{-2k(1/2-1/8)^2\}
 =e^{-9k/32}\le e^{-A}=\delta/m.
\]
A union bound proves simultaneous coverage, without requiring
independence between coordinates. The policy has a deterministic
query count $mrk=O(m\nu A/w^2)$: use $\nu/w^2\ge1$,
$A\ge\log20$, and $k<8A+2$. It is isolated, so it also supplies
an upper bound for the other two interfaces.

For the lower bound, use the independent Bernoulli hypercube in
the classwise learning argument of Appendix~\ref{app:variance_class}.
Every vertex is in $\mathcal F_\nu(\mathcal B)$ and therefore in
$\mathcal F_\nu(\mathcal C)$. That argument uses coverage and
almost-sure return only at these vertices. Its stopped-likelihood
identities compare pairs of vertices, and its expected-work
identities require finite expected work only there; an infinite
expectation at a vertex already proves the minimax lower bound.
Consequently the same proof gives
\[
 \mathfrak M_{\rm full}
   (\mathcal F_\nu(\mathcal C);\mathcal F_\nu(\mathcal C))
 \ge \frac{m\nu A}{70w^2}.
\]
Isolation and one barrier are restrictions of full coordination,
so this lower bound applies to them as well. Together with the
fixed-sample construction it proves the proposition. Here coverage
is restricted to the promised variance class;
Theorem~\ref{thm:variance_class} requires coverage over all bounded laws.

\section{Unrestricted noise}
\label{app:unstructured_noise}

Let $\mathcal I$ be the independent Bernoulli laws with
arbitrary means in $[1/4,3/4]$.

\begin{proposition}[Unrestricted interior Bernoulli means]
\label{prop:unstructured_noise}
For $\mathcal C=\mathcal B$ or $\mathcal V$,
\[
 \frac{m\log(m/\delta)}{280w^2}
 \le \mathfrak M_{\rm full}(\mathcal I;\mathcal C)
 \le \mathfrak M_{\rm bar}(\mathcal I;\mathcal C)
 \le \mathfrak M_{\rm iso}(\mathcal I;\mathcal C)
 \le m\left\lceil\frac2{w^2}\log\frac{2m}{\delta}\right\rceil.
\]
Thus every interface has minimax order
$m\log(m/\delta)/w^2$, for every worker partition.
\end{proposition}

\begin{proof}
At $\nu=1/4$, the learning hypercube in
Appendix~\ref{app:variance_class} consists of independent
Bernoulli means $1/2\pm3w/4$, all in $[1/4,3/4]$.
Every vertex therefore belongs to $\mathcal I$, and the
same mixture argument gives the displayed lower bound
$m\nu\log(m/\delta)/(70w^2)=m\log(m/\delta)/(280w^2)$
on this restricted class.

For the upper bound, take
$N=\lceil2w^{-2}\log(2m/\delta)\rceil$ observations at each
coordinate and return the clipped radius-$w/2$ intervals
about the empirical means.
Hoeffding's inequality bounds each miss by
$2e^{-Nw^2/2}\le\delta/m$.
A union bound gives simultaneous validity on all $\mathcal V$.
This fixed-sample policy is isolated under every partition
and costs exactly $mN$. Policy-class inclusions give the
intermediate inequalities.
\end{proof}

\section{Local block-query costs}
\label{app:block_pricing}

The separation extends to unit-cost queries that reveal a worker's
entire local block. Consider the same fixed ownership sets
$G_1,\ldots,G_g$, and let a unit-cost query $(h,t)$ reveal
$(X_{j,t})_{j\in G_h}$. The pair $(h,t)$ must be previously
unqueried; another worker may already have queried its own block
at row $t$. Choosing a row reveals no values by itself.
Write $N_h$ for worker $h$'s block-query count and
$S_{\rm blk}=\sum_hN_h$. The three acquisition interfaces,
simultaneous width-$w$ coverage, and requirement of almost-sure finite
return otherwise remain those of Section~\ref{sec:model}.
Full coordination may choose the next worker and row using
all past observations, but each worker's block is still purchased
separately. A query revealing the whole global vector at unit
price would be a different model.

Define $\mathfrak C_a^{\rm blk}(P;\mathcal C)$ and
$\mathfrak M_a^{\rm blk}(\mathcal D;\mathcal C)$ as in
Section~\ref{sec:model}, using block-query policies and
$S_{\rm blk}$ as the work. The narrow-support class
$\mathcal A_w(\mathcal C)$ is unchanged and is not a validity
promise.

\begin{proposition}[Local block pricing]
\label{prop:block_pricing}
Let $\mathcal C=\mathcal B$ or $\mathcal V$. Every isolated
block-query policy valid on all $\mathcal C$ satisfies
\[
 \E_P S_{\rm blk}\ge
 \frac{3g}{160w}(\lambda+\log g)
 \qquad(P\in\mathcal C).
\]
Every fully coordinated block-query policy valid on all
$\mathcal C$ satisfies
\[
 \E_P S_{\rm blk}\ge
 \frac{g}{8w}\log\frac1{2\delta}
 \ge\frac{3g\lambda}{160w}
 \qquad(P\in\mathcal C).
\]
Consequently, at every $P\in\mathcal A_w(\mathcal C)$,
\[
 \begin{aligned}
 \mathfrak C_{\rm iso}^{\rm blk}(P;\mathcal C)
 &\asymp \frac{g(\lambda+\log g)}w,\\
 \mathfrak C_{\rm bar}^{\rm blk}(P;\mathcal C)
 &\asymp\mathfrak C_{\rm full}^{\rm blk}(P;\mathcal C)
 \asymp\frac{g\lambda}w.
 \end{aligned}
\]
These are also the minimax orders on $\mathcal A_w(\mathcal C)$.
One fixed finite-cap policy per interface attains the upper
bounds throughout that class, with exact favorable-class counts
\[
 g[1+n(\delta/(2g))]\quad\text{in isolation},\qquad
 g[1+n(\delta/2)]\quad\text{with one barrier or full coordination},
\]
where $n(\gamma)=\lceil\log(1/\gamma)/[-\log(1-w/4)]\rceil$.
All these policies remain valid outside $\mathcal A_w(\mathcal C)$.
\end{proposition}

\begin{proof}
Choose one representative $j_h\in G_h$ per worker and an
endpoint $e_h$ at distance at least $1/2$ from its baseline
mean. Independently replacing $X_{j_h,t}$ by $e_h$ with
probability $4w$ moves that mean by at least $2w$.
Each fixed alternative remains an IID law in $\mathcal C$,
including when $\mathcal C=\mathcal B$. As in
Appendix~\ref{app:record_converse}, condition on the full
baseline array and policy seed. A no-hit event on the
$N_h$ baseline block queries reproduces the entire local
record, with conditional probability
\[
 \alpha_h=(1-4w)^{N_h}\ge e^{-8wN_h}.
\]
This induction includes adaptive row choices: all
nonrepresentative coordinates remain their baseline values.
Almost-sure return under the finite alternative family
justifies the conditional stopped records by Fubini;
alternative expected work need not be finite.

For isolation, attach independent fair bits to the workers
and perturb a representative exactly when its bit is one.
Simultaneous coverage decodes all bits, even with arbitrary
terminal pooling. Conditional independence and
Lemma~\ref{lem:record_ambiguity_main} give
$1-\delta\le\E\exp(-K/2)$, where $K=\sum_h\alpha_h$.
The main converse's Markov step yields $K\le10\delta$
on an event of probability at least $3/4$. On that event,
with $u_h=1/g$ and $q_h=\alpha_h/K$,
\[
 \frac{8wS_{\rm blk}}g
 \ge\frac1g\sum_h\log(1/\alpha_h)
 =\log g+\log(1/K)+D(u\|q)
 \ge\frac{\log g+\lambda}{5}.
\]
Averaging proves the isolated bound; infinite baseline
expected work satisfies it immediately.

For full coordination, use one fair bit: zero leaves the
array unchanged, and one perturbs the representative of
a uniformly chosen worker. Conditional on the baseline
array and seed, no mask hit at the chosen worker reproduces
the complete global record, because every other
queried block is unchanged. The conditional overlap is
therefore at least
\[
 \alpha=\frac1g\sum_h(1-4w)^{N_h}
 \ge e^{-8wS_{\rm blk}/g}.
\]
Declare the bit one when any representative's returned
interval excludes its baseline mean. Coverage makes this
decision correct under each alternative, so fair-bit
testing gives $\E\alpha\le2\delta$. Jensen yields
\[
 e^{-8w\E S_{\rm blk}/g}\le2\delta,
\]
which proves the coordinated bound, and hence the
lower bound for one barrier.

For the upper bounds, run Algorithm~\ref{alg:basic}
using a block purchase whenever a worker needs the next
row at all its coordinates. Use
$\gamma=\delta/(2g)$ in isolation and $\gamma=\delta/2$
with a barrier. Each worker buys one anchor row, then
$n(\gamma)$ checking rows. A failing release group buys
the next $N=\lceil(2/w^2)\log(4m/\delta)\rceil$ block
rows at each of its workers and reports the fallback
means with clipped radius-$w/2$ intervals. All counts
and phase boundaries are fixed before observing values.

The proof of Appendix~\ref{app:basic_upper} applies
unchanged: one false candidate bounds a group's erroneous
release by $\gamma$, and the candidate allowances total
$\delta/2$. Each prescribed fallback interval has
unconditional miss probability at most $\delta/(2m)$;
union over all $m$ coordinates contributes at most
$\delta/2$, including after selection for fallback.
Thus coverage and finite return hold on every bounded
law. On unknown narrow supports all checks pass, giving
the stated exact block counts. Since
$n(\gamma)\asymp w^{-1}\log(1/\gamma)$, these uniform
upper policies and pointwise lower bounds establish
both the pointwise and minimax orders.
\end{proof}

Here the entropy is $\log g$ even for unequal ownership
sets: every additional check costs one block query at
each worker. Scalar pricing instead weights that check
by $b_h$ and produces the size-weighted entropy $H$.
The block result preserves the cost of separate local
acquisition while allowing all coordinates within a
worker to arrive together.

\section{Details of the two-worker example}
\label{app:two_worker}

Use the endpoint check of Appendix~\ref{app:finite_endpoint}
with $m=g=2$, $w=1/16$
and $\delta=1/32$. An anchor of $0$ proposes $[0,w]$ and an anchor
of $1$ proposes $[1-w,1]$. A coordinate passes if it has an
endpoint anchor and every fresh check equals it. A false endpoint
proposal passes $n$ such checks with probability at most $(1-w)^n$
conditional on the anchors.

Isolation releases locally and reserves $\delta/(2m)=1/128$
per worker for false release. One exchange releases both proposals
on a joint pass with allowance $\delta/2=1/64$: erroneous joint release
requires a false proposal to pass, so a union over the two
coordinates is unnecessary. After failure, the affected release group
takes the next $N=\lceil(2/w^2)\log(4m/\delta)\rceil$ observations
per coordinate and reports clipped radius-$w/2$ intervals around their
means. These blocks are fixed in advance. The union of latent fallback
misses contributes at most $\delta/2$ by Hoeffding's inequality,
giving simultaneous coverage at every bounded law. All counts have
deterministic caps.

With $d=\log(16/15)$, the bounds in Appendix~\ref{app:finite_endpoint}
give $75d<7\log2<76d$ and $64d<6\log2<65d$. The check
counts are therefore $\lceil\log(128)/d\rceil=76$ in isolation
and $\lceil\log(64)/d\rceil=65$ with one exchange.
At deterministic endpoint laws, both checks pass. Including the anchors,
the per-worker counts are $77$ and $66$. The saving is $22$
observations in total. A failed joint check sends both workers to
fallback, which can increase cost relative to isolation. The separate
continuation construction in Proposition~\ref{prop:continuation}
establishes pathwise dominance against its matched isolated policy.

\section{Pilot-screened release: analysis and experiments}
\label{app:pilot_release}

We analyze Algorithm~\ref{alg:pilot_overview} and compare it with
matched isolation, stronger isolated controls, and full-budget CSs.
Coverage holds at every bounded law. We derive work bounds for mixed
laws and measure sample costs on synthetic data and repeated LLM responses.

\subsection{Algorithm and coverage}

\begin{algobox}{alg:pilot_overview}{Pilot-screened shared release}
\begin{enumerate}
\item Take $k$ observations per coordinate. An all-zero or all-one
pilot proposes $[0,w]$ or $[1-w,1]$; only these coordinates enter
the shared check. Run a CS with allowance $\delta/(2m)$ for every mean.
\item For each eligible coordinate, run the fresh endpoint check
concurrently with its CS, using threshold $4/\delta$ and cap $B$. Each worker sends its
all-pass bit and receives their conjunction.
\item If all pass, release the eligible proposals. Otherwise extend
the same checks at worker $h$ to threshold $4m/(\delta b_h)$ with
the same cap. Release its eligible proposals together if all pass;
use CS intervals for the remaining coordinates.
\item Coordinates excluded by the pilot complete their CSs in either
case. Charge the pilot and every subsequent observation.
\end{enumerate}
\end{algobox}

Take a fixed pilot of $k$ observations per coordinate. Let $R$ contain
coordinates whose pilots are all zero or all one, proposing $[0,w]$
and $[1-w,1]$, respectively. Coordinates outside $R$ still receive
intervals, using their CSs. Conditional on the complete pilot, both $R$
and the candidates are fixed. Validation never changes membership.
Orient fresh scores as $Y=X$ for a zero candidate and $Y=1-X$ for a
one candidate. With $p=w/8$, the post-pilot check process is
\[
 E_{j,n}=\prod_{t=k+1}^{k+n}
   \left(\frac p w\right)^{Y_{j,t}}
   \left(\frac{1-p}{1-w}\right)^{1-Y_{j,t}}.
\]
Concurrently invert the Jeffreys mixture
\[
 M_{j,t}(q)=
 \frac{\operatorname B(s_{j,t}+1/2,t-s_{j,t}+1/2)}
 {\operatorname B(1/2,1/2)q^{s_{j,t}}(1-q)^{t-s_{j,t}}},
 \qquad s_{j,t}=\sum_{u=1}^t X_{j,u},
\]
at level $1/\alpha$, with $\alpha=\delta/(2m)$, to obtain
a CS using every observation, including the pilot. Let $T_j$
be its first scheduled width-$w$ completion at or after the pilot.

The initial check passes only if $E_{j,n}\ge4/\delta$
strictly before $T_j$, within $B=\lceil16/w\rceil$ post-pilot
observations. A tie with the CS or an exhausted cap fails the check.
Each worker sends the conjunction over its eligible coordinates;
an empty conjunction is true. Global pass releases every candidate
in $R$. Otherwise worker $h$ extends those same prefixes to
threshold $4m/(\delta b_h)$, with the same cap and tie rule.
It releases all its eligible candidates together on local pass;
remaining coordinates complete their CSs. Coordinates outside $R$
complete CSs under either outcome. Fixed public phase boundaries
and silent waiting require only the stated one-bit exchange.

Matched isolation omits the global release and starts with these
stricter local checks. Tuned isolation instead uses threshold
$2m/(\delta b_h)$ and the same CSs. These two comparators use the
identical pilot rule. An additional unfiltered isolated control uses
one endpoint anchor, post-anchor checks at $2m/(\delta b_h)$, and
the same CSs, cap and tie rule. Full-budget CS uses $\alpha=\delta/m$
without candidate checks. Every comparator has the same family
coverage target and fixed ownership.

\begin{proposition}[Pilot-defined release and continuation]
\label{prop:pilot_release}
The shared policy has simultaneous coverage at least $1-\delta$
and finite return at every $P\in\mathcal V$. The stated isolated
controls are also valid. Let $A$ be the global-pass event, $K_{0j}$
the initial completion count for $j\in R$, and $L_j$ the matched isolated
count on the same complete array. Then, pathwise,
\[
 S_{\rm matched}-S_{\rm shared}
 =\ind_A\sum_{j\in R}(L_j-K_{0j})\ge0,
 \qquad S_{\rm shared}\le S_{\rm matched}\le\sum_jT_j.
\]
The whole pilot is charged. This comparison does not assert dominance
over tuned isolation, unfiltered isolation, or full-budget CSs.
\end{proposition}

\begin{proof}
Conditional on the complete fixed-length pilot, future replicate
vectors remain IID. A false eligible candidate has oriented mean
greater than $w$. Its check factor satisfies
\[
 \left(\frac p w\right)^y
 \left(\frac{1-p}{1-w}\right)^{1-y}
 \le y\frac p w+(1-y)\frac{1-p}{1-w},\qquad 0\le y\le1.
\]
The decreasing chord has expectation at most one under this null.
Ville's inequality bounds any crossing at allowance $\gamma$ by
$\gamma$. If $R$ contains a false candidate, fix one using only the
means and pilot. Erroneous global release requires its crossing,
with conditional probability at most $\delta/4$. For each worker
with a false eligible candidate, fix one likewise. Erroneous local
release implies its unconditional crossing at allowance
$\delta b_h/(4m)$. Union over workers costs another $\delta/4$,
without conditioning on global failure or selecting candidates
from validation outcomes.

At $q=\theta_j$, the same chord inequality, integrated over a
Jeffreys prior, makes $M_{j,t}(q)$ an e-process for bounded scores.
The unconditional time-uniform CS event contains every selected CS
error, including those selected by the pilot. Its family allowance
is $m\alpha=\delta/2$. No conditional CS coverage given the pilot
is needed. Adding the three allowances proves coverage. Matched
isolation uses at most $3\delta/4$; tuned and unfiltered isolation
use at most $\delta$. Within-row dependence is permitted throughout.

For finite return, the Jeffreys density is at least $2/\pi$.
On the interval obtained by contracting $[0,1]$ toward $s_{j,t}/t$
by a factor $1/(t+1)$, the likelihood is at least
$(t/(t+1))^t$ times its maximum. Consequently the CS width is at most
\[
 \sqrt{\frac2t\left[\log(1/\alpha)
       +\log\!\left(\frac{\pi e(t+1)}2\right)\right]}.
\]
A sufficiently large deterministic scheduled count bounds every
$T_j$. For eligible coordinates, nested first-passage thresholds
give $K_{0j}\le K_{hj}\le L_j\le T_j$, where $K_{hj}$ is the local
completion count. On $A^c$ shared and matched isolation acquire the same
records. On $A$ the eligible counts are $K_{0j}$; ineligible counts
stay $T_j$ in both policies. Subtraction gives the identity.
\end{proof}

The pathwise identity isolates the contribution of feedback relative
to matched isolation. The following analysis establishes finite work
bounds for this policy on mixed workloads.

\subsection{Finite work bounds for heterogeneous coordinates}
\label{app:mixed_work}

The pilot can separate stable coordinates from noisy ones without removing
any mean from the report. The following bounds apply to the
policy with checks after every observation, unknown marginal variances,
and arbitrary dependence between coordinates.

Write $\alpha=\delta/(2m)$, $a=\log((1-w/8)/(1-w))$, and
\[
 n_0=\left\lceil\frac{\log(4/\delta)}a\right\rceil,
 \qquad t_0=k+n_0.
\]
Let $t_e$ be the CS completion count on a constant endpoint stream,
including the pilot. It is the same at zero and one, and equals the first
integer $t\ge k$ such that
\[
 1-\exp\!\left\{\frac1t\left[
 \log\frac{\operatorname B(1/2,t+1/2)}{\operatorname B(1/2,1/2)}
 +\log\alpha\right]\right\}\le w.
\]
For worker $h$, put
\[
 n_h=\left\lceil\frac{\log(4m/(\delta b_h))}a\right\rceil,
 \qquad
 t_h=\begin{cases}
 k+n_h,& n_h\le B\text{ and }k+n_h<t_e,\\
 t_e,&\text{otherwise}.
 \end{cases}
\]
These are the matched local completion counts on constant streams.
A tie is resolved in favor of the CS, as specified by the policy.

\begin{proposition}[Mixed-workload cost]
\label{prop:mixed_work}
Suppose $D$ is a set of deterministic endpoint coordinates, and let
$Q=\{1,\ldots,m\}\setminus D$. The coordinates in $Q$ may have any
bounded marginal laws. Define
\[
 q=\min\!\left\{1,\sum_{j\in Q}
       \bigl[\Prb\{X_j=0\}^{k}+\Prb\{X_j=1\}^{k}\bigr]\right\}.
\]
If $n_0\le B$ and $t_0<t_e$, then
\begin{align*}
 \E S_{\rm shared}
 &\le |D|t_0+\sum_{j\in Q}\E T_j+|D|(t_e-t_0)q,\\
 \E(S_{\rm matched}-S_{\rm shared})
 &\ge(1-q)\sum_{j\in D}(t_{h(j)}-t_0).
\end{align*}
Here $T_j$ is the all-observation CS completion count and $h(j)$ is
the owner of coordinate $j$. The policy is not given $D$, $Q$, or their
laws. Coverage continues to hold at every bounded law.
\end{proposition}

\begin{proof}
Let $F$ be the event that at least one coordinate in $Q$ is eligible.
Independence across replicate rows gives an eligibility probability
$\Prb\{X_j=0\}^k+\Prb\{X_j=1\}^k$ for each such coordinate.
The union bound gives $\Prb(F)\le q$, regardless of within-row dependence.

On $F^c$, the eligible set is exactly $D$. Every eligible fresh score
equals its proposed endpoint, so its log check process increases by $a$
per observation. Each initial check passes at $t_0$, before either its
CS or its cap, and the global conjunction passes. Each coordinate in
$Q$ completes its CS. On $F$, a coordinate in $D$ still uses at most
$t_e$ observations, and a coordinate in $Q$ uses at most $T_j$.
Thus, pathwise,
\[
 S_{\rm shared}\le |D|t_0+\sum_{j\in Q}T_j
                       +\ind_F|D|(t_e-t_0).
\]
Taking expectations proves the first bound without conditioning any
CS guarantee or expectation on the pilot.

On $F^c$, matched isolation uses exactly $t_{h(j)}$ observations at
each $j\in D$, and the same $T_j$ observations at every $j\in Q$.
Its saving is therefore the stated sum. On $F$ the saving is
nonnegative by Proposition~\ref{prop:pilot_release}. Averaging proves
the second bound. The sets $D$ and $Q$ specify the work class;
coverage holds over all bounded laws.
\end{proof}

For $m=128$, $k=16$, $w=1/16$, $\delta=.05$, and singleton ownership,
$n_0=78$, $t_0=94$, $t_h=179$, and $t_e=182$.
If 126 coordinates are deterministic and the other two are
Bernoulli$(1/2)$, then $q=2^{2-16}$ and
\[
 \E(S_{\rm matched}-S_{\rm shared})
 \ge (1-2^{-14})\,126(179-94)>10{,}709.
\]
The first bound includes complete CS costs for both noisy means.
The deterministic coordinates define the analytic example; response
probabilities in the model evaluation are unknown.

There is also a finite bound when eligible Bernoulli coordinates have
nonzero error rates. Conditional on the complete pilot, let
$\mu_j$ be the mean of the oriented fresh score at eligible coordinate
$j$. Write
\[
 t_{\min}=\left\lfloor
    \frac{\log(1/\alpha)}{-\log(1-w)}\right\rfloor+1,
 \qquad
 \ell_h=\min\!\left\{t_{\min},
 k+\left\lceil\frac{\log(4m/(\delta b_h))}{a}\right\rceil\right\}.
\]
Choose positive integers $n_j\le B$ with $k+n_j<t_{\min}$, and define
\[
 \beta_j=\Prb\!\left\{\operatorname{Binomial}(n_j,\mu_j)
 >\frac{a n_j-\log(4/\delta)}{a+\log8}\right\}.
\]
These analysis counts may depend on the law and pilot, but not on fresh
validation data. The policy uses none of them.

\begin{proposition}[Nonzero-error release bound]
\label{prop:bernoulli_release}
For Bernoulli coordinates and $k<t_{\min}$, the same implemented policy
satisfies, conditional on its complete pilot $\mathcal F_k$,
\[
 \E[S_{\rm matched}-S_{\rm shared}\mid\mathcal F_k]
 \ge\left(1-\sum_{j\in R}\beta_j\right)_+
       \sum_{j\in R}(\ell_{h(j)}-k-n_j)_+.
\]
The bound allows different means at every coordinate and arbitrary
dependence between coordinates. An empty eligible set gives zero saving.
\end{proposition}

\begin{proof}
First, $T_j\ge t_{\min}$ for every bounded observation sequence.
To see this, let $x=s/t$ be its empirical mean and consider
$q_-=(1-w)x$ and $q_+=(1-w)x+w$. Each assigns both endpoint outcomes
at least $1-w$ times their probabilities at $x$. Their likelihoods
are therefore at least $(1-w)^t$ times the maximum likelihood.
The Jeffreys mixture likelihood is strictly below that maximum, so
$M_t(q_\pm)<(1-w)^{-t}$. If $t\le\log(1/\alpha)/[-\log(1-w)]$,
both points are strictly within the CS. They are $w$ apart, and
the CS extends beyond at least one of them, hence its width exceeds $w$.

Each log check increment is at most $a$. A local candidate cannot
cross before $k+\lceil\log(4m/(\delta b_h))/a\rceil$, and its
alternative CS return cannot occur before $t_{\min}$. Consequently
every eligible matched count is at least $\ell_h$.

Conditional on the pilot, the sum of $n_j$ oriented fresh Bernoulli
scores is binomial with parameter $\mu_j$, and its log check value
is $a n_j-(a+\log8)\sum Y_{j,t}$. Except on an event of probability
$\beta_j$, it crosses by $k+n_j$, before its CS and within the cap.
A union bound shows that all eligible checks do so with conditional
probability at least $(1-\sum_{j\in R}\beta_j)_+$. On this event
the global check passes and $K_{0j}\le k+n_j$ for every eligible $j$.
The pathwise identity of Proposition~\ref{prop:pilot_release} then
gives the displayed saving, using nonnegativity coordinatewise.
Off this event the saving remains nonnegative.
\end{proof}

\subsubsection{Comparison with the unfiltered isolated control}

The unfiltered isolated control uses a single anchor instead of the
$k$-observation pilot. With singleton ownership its allowance is
$\gamma=\delta/(2m)$, and it runs the same half-budget CS concurrently
with the endpoint check. On a deterministic endpoint stream its count is
\[
 t_u=1+\left\lceil\frac{\log(1/\gamma)}a\right\rceil,
\]
provided its check finishes within the cap and strictly before $t_e$.
Let $C$ be any deterministic upper bound on every $T_j$, obtained from
the CS-width bound in Proposition~\ref{prop:pilot_release}.

\begin{proposition}[Unfiltered-control work bound]
\label{prop:unfiltered_bound}
Assume the conditions of Proposition~\ref{prop:mixed_work}, singleton
ownership, and $k<t_{\min}$. Suppose also that
$w<\theta_j<1-w$ for each $j\in Q$, and that the count $t_u$ above
finishes before the CS and within its cap. Then
\[
 \E(S_{\rm unfiltered}-S_{\rm shared})
 \ge |D|(t_u-t_0)-|D|(t_e-t_0)q-|Q|C\gamma.
\]
This is a comparison with the specified unfiltered isolated control,
not with every valid isolated policy.
\end{proposition}

\begin{proof}
The CS completion times in the two procedures coincide: the
path-independent lower bound $T_j\ge t_{\min}>k$ ensures that acquiring
the complete pilot does not delay a CS stop. At $j\in Q$, every possible
endpoint candidate proposed by the unfiltered control is false.
Conditional on its one anchor, Ville's inequality bounds a candidate
release by $\gamma$. An interior anchor proposes no candidate. Thus its
unconditional release probability is at most $\gamma$.

Write $U_j$ for this control's count at $j\in Q$. It equals $T_j$ unless
the candidate releases, and $0\le T_j-U_j\le C$ otherwise. Hence
$\E U_j\ge\E T_j-C\gamma$. Every coordinate in $D$ costs exactly
$t_u$, so
\[
 \E S_{\rm unfiltered}\ge |D|t_u+
                \sum_{j\in Q}\E T_j-|Q|C\gamma.
\]
Subtracting the shared-work upper bound in
Proposition~\ref{prop:mixed_work} proves the claim. Each check is
analyzed under its own pilot, and the comparison uses
unconditional expectations on the common response array.
\end{proof}

\begin{proof}[Proof of Proposition~\ref{prop:finite_mixed_controls}]
Here $t_0=94$, $t_h=179$, $t_e=182$, and $q=2^{-14}$, as computed above.
The unfiltered check uses $t_u=152<182$ observations, within its cap.
Also $t_{\min}=133>16$. Taking $C=16{,}384$ is valid because
\[
 \sqrt{\frac{2}{16{,}384}
 \left[\log5120+\log\!\left(\frac{\pi e(16{,}385)}2\right)\right]}
 <.051<1/16.
\]
Both noisy means equal $1/2$, so Proposition~\ref{prop:unfiltered_bound}
gives
\[
 \E(S_{\rm unfiltered}-S_{\rm shared})
 \ge126(152-94)-126(182-94)2^{-14}
       -2(16{,}384)\frac{.05}{256}>7{,}300.
\]
Proposition~\ref{prop:mixed_work} gives the matched-control bound.
Both procedures estimate every coordinate with coverage over all bounded laws.
\end{proof}

These bounds quantify how screening permits shared release in the
presence of noisy coordinates, and how nonzero error rates can obstruct it.
The comparison with unfiltered isolation uses the mixed-law conditions in
Proposition~\ref{prop:unfiltered_bound}.

\subsection{Evaluation setup and addition results}

All trials use Qwen2.5-1.5B-Instruct\footnote{Model revision:
\texttt{989aa7980e4cf806f80c7f}\allowbreak\texttt{ef2b1adb7bc71aa306}.}
with temperature $0.8$ and top-$p$ $0.95$.
We sample 128 addition tasks uniformly without replacement from the
8,100 ordered pairs of two-digit operands, using NumPy's default random
generator with seed 20261021. Index $i\in\{0,\ldots,8099\}$ corresponds
to $a=10+\lfloor i/90\rfloor$ and $b=10+(i\bmod90)$.
For each pair, the prompt is ``Compute $a$ + $b$. Reply with only the
integer answer.'' We substitute the operands and apply the model's
standard chat template. Responses are limited to 64 completion tokens.
A response scores one only if generation finishes normally and,
after surrounding whitespace is removed, the full text is an integer
equal to $a+b$. All other responses score zero.

The primary policy uses $k=16$, $w=1/16$, $\delta=.05$, one
coordinate per worker, and checks after every observation. We use
two development batches to set the policy and four separate
evaluation replicates on the same 128 tasks. Sensitivity analyses
use $k=8$, checks every 32 observations, and equally sized ownership
groups with $g=4,8,16,128$.

Each response has a deterministic seed indexed by evaluation replicate,
coordinate, and trial.\footnote{For zero-based evaluation replicate $r$,
coordinate $j$, and trial $t$, the seed is the low 63 bits of the first
eight SHA256 bytes of the string
\texttt{pilot-release-prospective-v1:}\allowbreak\texttt{20261021:r:j:t},
with the indices substituted.}
We generate common response prefixes in chunks of 32 until each
half-budget CS completes on that grid. Each method uses the same
response streams and is charged for its own prefixes. Generation is
capped at 200,000 responses and 30 minutes. The four evaluation
replicates contain 130,560 unique responses, 446,208 completion
tokens, and no truncations. The first 32 responses per task and replicate
contain 16,110 successes out of 16,384 ($98.3\%$).

The primary shared check passes on 126 eligible coordinates in
replicates 1, 3 and 4. Replicate 2 admits 127 and fails globally.
Matched isolation averages
$30{,}956.25$ responses, giving a mean feedback saving
of $8{,}032.5$ ($25.9\%$). Tuned filtered
isolation averages $29{,}444.25$, and the stronger unfiltered
isolated control averages $27{,}554.25$. The shared method averages
$76{,}954$ completion tokens versus $100{,}539$ for full-budget CSs.
Costs count responses and completion tokens on common prefixes.
Response batches are the unit of replication; tasks remain fixed.
The response probabilities are unknown, and simultaneous coverage
follows from Proposition~\ref{prop:pilot_release}.

\begin{table}[tbp]
\centering
\small
\begin{tabular}{lrrrl}
\hline
Replicate & One exchange & Isolated check + CS & Full CS & Shared check\\
\hline
1 & 20{,}253 & 27{,}561 & 29{,}443 & Pass\\
2 & 31{,}145 & 27{,}743 & 29{,}602 & Fail\\
3 & 20{,}067 & 27{,}375 & 29{,}307 & Pass\\
4 & 20{,}230 & 27{,}538 & 29{,}512 & Pass\\
Mean & 22{,}923.75 & 27{,}554.25 & 29{,}466 & $3/4$\\
\hline
\end{tabular}
\caption{Scored-response counts for four evaluation replicates at fixed singleton ownership. Each method estimates all 128 success probabilities. The isolated check uses one anchor, allowance $\delta/(2m)$ and half-budget CSs. Full CS spends the entire family allowance on CSs.}
\label{tab:prospective}
\end{table}

\subsection{Sensitivity to task noise and ownership}

We also sample 16 questions uniformly without replacement from the
1,319-question GSM8K test set, using NumPy's default random generator
with seed 20261020. Prompts request concise reasoning ending in
``The answer is N.'' The last numeric answer in that phrase must match exactly, with
missing or token-capped responses scoring zero. The cap is 256
tokens. The two response batches contain 276,960 responses and
59,544,743 completion tokens; pilot responses are $38.6\%$ correct
and $40.1\%$ truncated.

The shared check fails on both GSM8K batches. It uses $39{,}109$ and
$38{,}351$ responses, compared with $36{,}451$ and $35{,}768$ for
full-budget CSs. Pilot homogeneity alone is
insufficient for shared release. On addition, reducing the pilot to
$k=8$ gives a shared pass in one of two
development batches and one of four evaluation replicates. Checking
every 32 observations then costs more than the unfiltered isolated
control on average (Table~\ref{tab:pilot_sensitivity}).

\begin{table}[htbp]
\centering
\scriptsize
\begin{tabular}{lrrcrrr}
\hline
Suite & $k$ & Grid & Passes & One exchange & Isolated check + CS & Full CS\\
\hline
GSM8K (dev.) & 16 & 1 & 0/2 & 38{,}730 & 38{,}567 & 36{,}109.5\\
GSM8K (dev.) & 16 & 32 & 0/2 & 39{,}024 & 38{,}832 & 36{,}384\\
GSM8K (dev.) & 8 & 1 & 0/2 & 38{,}644 & 38{,}567 & 36{,}109.5\\
GSM8K (dev.) & 8 & 32 & 0/2 & 38{,}960 & 38{,}832 & 36{,}384\\
Addition (dev.) & 16 & 1 & 2/2 & 20{,}550.5 & 27{,}858.5 & 29{,}794\\
Addition (dev.) & 16 & 32 & 2/2 & 20{,}848 & 28{,}912 & 32{,}480\\
Addition (dev.) & 8 & 1 & 1/2 & 24{,}897.5 & 27{,}858.5 & 29{,}794\\
Addition (dev.) & 8 & 32 & 1/2 & 26{,}896 & 28{,}912 & 32{,}480\\
Addition (eval.) & 16 & 1 & 3/4 & 22{,}923.75 & 27{,}554.25 & 29{,}466\\
Addition (eval.) & 16 & 32 & 3/4 & 23{,}568 & 28{,}608 & 32{,}144\\
Addition (eval.) & 8 & 1 & 1/4 & 27{,}270.75 & 27{,}554.25 & 29{,}466\\
Addition (eval.) & 8 & 32 & 1/4 & 29{,}616 & 28{,}608 & 32{,}144\\
\hline
\end{tabular}
\caption{Sensitivity to pilot size and checking frequency at singleton ownership. Each row averages two development batches or four evaluation replicates, with a fixed task set within each suite. Grid denotes the number of observations between checks. The primary setting is $k=16$, grid 1; a short pilot can admit a noisy coordinate and block shared release.}
\label{tab:pilot_sensitivity}
\end{table}

\begin{table}[htbp]
\centering
\small
\begin{tabular}{rrrrr}
\hline
$g$ & One exchange & Matched isolated & Tuned filtered & Unfiltered isolated\\
\hline
4 & 21{,}482.25 & 23{,}750.25 & 22{,}328.25 & 22{,}598.25\\
8 & 21{,}575.25 & 24{,}977.25 & 23{,}510.25 & 23{,}750.25\\
16 & 21{,}858 & 26{,}488.5 & 24{,}873.25 & 23{,}830.25\\
128 & 22{,}923.75 & 30{,}956.25 & 29{,}444.25 & 27{,}554.25\\
\hline
\end{tabular}
\caption{Ownership sensitivity on the four addition evaluation replicates, with $k=16$ and checks after every observation. Workers own equal numbers of coordinates. Full-budget CSs cost $29{,}466$ at every partition. Matched isolation uses at most $3\delta/4$ family error; both tuned isolated controls and full-budget CS use $\delta$.}
\label{tab:pilot_ownership}
\end{table}

Table~\ref{tab:pilot_ownership} varies the number of workers $g$.
Each feedback comparison holds $g$ fixed and estimates the same
family of success probabilities, including prompts ineligible for
shared release. Both success probabilities near zero and those near
one have low variance and can therefore be inexpensive to estimate.

\Needspace{22\baselineskip}
\subsection{Synthetic Bernoulli experiments}

We simulate independent Bernoulli coordinates with
$m=16,128,512$, and probabilities $0,.001,.01,.1,.5$, plus a
heterogeneous case with $m-1$ zero means and one mean $1/2$.
Each case uses two replicates and pilot lengths $k=8,16$.
Table~\ref{tab:pilot_controlled} reports $k=16$. The shared policy
saves samples at low noise. At $p=.1$ and $.5$, the shared checks
fail, and half-budget CSs cost more than full-budget CSs. These
simulations illustrate the noise dependence of this policy.

\begin{table}[htbp]
\centering
\scriptsize
\begin{tabular}{rlcrrrr}
\hline
$m$ & Law & Releases & One exchange & Matched & Tuned & Full CS\\
\hline
16 & $p=0$ & 2/2 & 1{,}504 & 2{,}288 & 2{,}080 & 2{,}192\\
16 & $p=.001$ & 2/2 & 1{,}576 & 2{,}372.5 & 2{,}153.5 & 2{,}296\\
16 & $p=.01$ & 1/2 & 2{,}950 & 3{,}345.5 & 3{,}140.5 & 3{,}438.5\\
16 & $p=.1$ & 0/2 & 31{,}209 & 31{,}209 & 31{,}209 & 29{,}061.5\\
16 & $p=.5$ & 0/2 & 89{,}963 & 89{,}963 & 89{,}963 & 84{,}019\\
16 & One noisy & 2/2 & 7{,}033 & 7{,}768 & 7{,}573 & 7{,}307\\
128 & $p=0$ & 2/2 & 12{,}032 & 22{,}912 & 21{,}376 & 21{,}888\\
128 & $p=.001$ & 2/2 & 12{,}788 & 24{,}079 & 22{,}472 & 23{,}373.5\\
128 & $p=.01$ & 0/2 & 39{,}183.5 & 39{,}183.5 & 37{,}961 & 38{,}149\\
128 & $p=.1$ & 0/2 & 295{,}491 & 295{,}491 & 295{,}491 & 278{,}712.5\\
128 & $p=.5$ & 0/2 & 861{,}614 & 861{,}614 & 861{,}614 & 814{,}463\\
128 & One noisy & 2/2 & 18{,}669.5 & 29{,}464.5 & 27{,}940.5 & 28{,}080.5\\
512 & $p=0$ & 2/2 & 48{,}128 & 104{,}448 & 98{,}304 & 98{,}816\\
512 & $p=.001$ & 2/2 & 51{,}734.5 & 109{,}534.5 & 102{,}890.5 & 105{,}020.5\\
512 & $p=.01$ & 0/2 & 174{,}338.5 & 174{,}338.5 & 165{,}202.5 & 167{,}003\\
512 & $p=.1$ & 0/2 & 1{,}324{,}004.5 & 1{,}324{,}004.5 & 1{,}324{,}004.5 & 1{,}256{,}453\\
512 & $p=.5$ & 0/2 & 3{,}822{,}700 & 3{,}822{,}700 & 3{,}822{,}700 & 3{,}634{,}766.5\\
512 & One noisy & 2/2 & 55{,}498.5 & 111{,}708.5 & 105{,}576.5 & 105{,}720.5\\
\hline
\end{tabular}
\caption{Synthetic sample costs averaged over two replicates, with $k=16$, checks after every observation, and singleton ownership. Releases counts nonempty shared releases; an empty eligible set saves no samples. One noisy means $m-1$ zero coordinates and one Bernoulli$(1/2)$ coordinate.}
\label{tab:pilot_controlled}
\end{table}

\end{document}